\documentclass{article}
\PassOptionsToPackage{table}{xcolor}
\usepackage{iclr2027_conference,times}

\usepackage{amsmath,amsfonts,bm}

\usepackage{hyperref}
\usepackage{url}
\usepackage{xspace}
\usepackage{amssymb}
\usepackage{graphicx}
\usepackage{booktabs}
\usepackage{multirow}
\usepackage{wrapfig}
\usepackage{enumitem}
\usepackage{tcolorbox}
\usepackage{algorithm}
\usepackage{algpseudocode}
\usepackage{subcaption}
\usepackage[table]{xcolor}
\newcommand{\methodname}{\textsc{LEAH}\xspace}

\title{LEAH: Jointly Training LLM Agents to Act and Revise Their Harness}

\author{Jiangweizhi Peng$^{1}$\thanks{Part of this work was done while J.~Peng was a research intern at GE HealthCare, Bellevue, WA, and while A.~Elmahdy was affiliated with GE HealthCare.} \quad Adel Elmahdy$^{2}$\footnotemark[1] \quad Jiaxiang Li$^{3}$ \quad Ruida Zhou$^{4}$ \quad George Cheng$^{5}$ \\
\textbf{Taha Kass-Hout$^{5}$ \quad Cao Xiao$^{5}$ \quad Mingyi Hong$^{1}$} \\[4pt]
$^{1}$University of Minnesota \quad $^{2}$Uber \quad $^{3}$Virginia Tech \quad $^{4}$Amazon AGI \quad $^{5}$GE HealthCare\\
}

\iclrfinalcopy
\begin{document}
\maketitle
\lhead{Preprint}

{\renewcommand{\thefootnote}{}%
 \footnotetext{\raggedright Corresponding authors: Jiangweizhi Peng (\texttt{peng0504@umn.edu}) and Adel Elmahdy (\texttt{adel.elmahdy@uber.com}).}}

\begin{abstract}
Large language model (LLM) agents rely on a harness that structures their context and mediates their interactions with tools and the environment. A useful harness must fit what the model can already do and adapt to what the task requires at each step. Most existing approaches fall short on both counts: they optimize either the model or the harness while holding the other fixed, and the resulting harness applies the same guidance throughout a task. We propose \methodname, which jointly trains an agent to decide when and how to revise its harness during execution and to take environment actions under the resulting harness. A harness revision can shape multiple subsequent actions, making its value depend on the execution behavior it induces. To account for this dependence, \methodname uses hierarchical reinforcement learning with separate advantage estimates that credit revisions for downstream execution and evaluate environment actions relative to their harness context. Across three agent benchmarks, \methodname outperforms both training under a fixed harness and joint training without hierarchical credit assignment. It achieves a 96.43\% success rate on ALFWorld, a task goal completion score of 65.48 on AppWorld Test-Normal, and a 76.04\% success rate on MedAgentGym. Our analysis further shows that joint hierarchical training leads the model and its harness to co-adapt: harness revisions become more relevant and actionable, and the model becomes better at leveraging them during execution.
\end{abstract}

\section{Introduction}
\label{sec:intro}
\vspace{-5pt}

Large language model (LLM) agents are increasingly capable of carrying out complex tasks, from daily assistance to scientific problem solving. An LLM agent consists of two central components: the underlying model and its \textbf{harness}, everything surrounding the model that determines what the model sees and how its outputs act on the environment, such as prompts, memory, skills, tools, and runtime logic. An agent's behavior is thus shaped not only by the model's capabilities but also by the harness through which those capabilities are expressed; indeed, the same model can perform very differently under different harnesses \citep{li2026findingrightfitmodelharness,lee2026metaharness}. This dependence has made the harness itself an important target of optimization: recent work on harness and context engineering has improved agent performance by refining prompts, skills, tool interfaces, or the surrounding runtime for a given model \citep{zhang2026agentic,lee2026metaharness,chen2026failed,yang2026skillopt}.

Optimizing the harness around a given model supports modular development: the harness can be inspected, reused, or replaced without modifying the model. In this work, we take a complementary view and treat the agent as an \emph{integrated system} of model and harness. Because the value of a harness depends on how well the model can use it, we aim to improve both the guidance the harness provides and the model's ability to act on that guidance.

In agentic tasks, however, the harness a model needs can change as execution unfolds. An agent may encounter an unexpected tool failure, find that a previously useful procedure no longer applies, or discover a better strategy along the way. A harness fixed in advance may not anticipate every situation that arises during execution, and trying to cover them all yields long context, much of it irrelevant to the current run, that can distract the model \citep{yang2025llmreasoningdistractedirrelevant}. A natural alternative is to revise the harness based on execution feedback, as explored in recent work \citep{karten2026continual,ning2026evoharness}. We study an agent that makes these revisions while performing the task: based on its interaction history, it decides whether and how to revise its harness, and then continues acting under the new version.
\begin{wrapfigure}{r}{0.52\textwidth}
    \centering
    \vspace{-0.8em}
    \includegraphics[width=\linewidth]{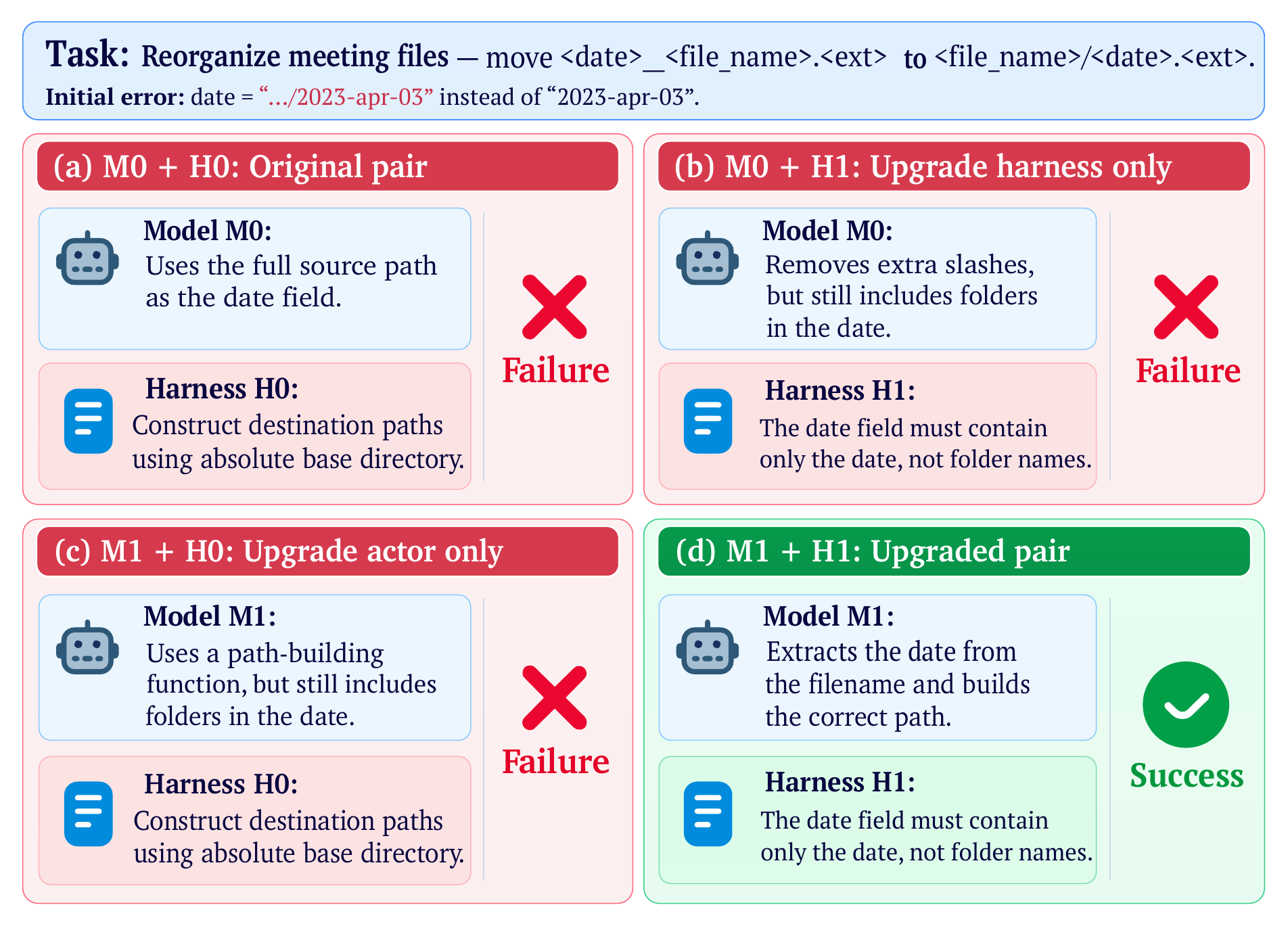}
    \caption{The harness and execution must improve together. Starting from the same point in an AppWorld episode, we combine the harness ($H$) and subsequent execution ($M$) from the agent before (0) and after (1) training. Improving only the harness (b) or only the execution (c) leaves the error unresolved; only the improved pair (d) succeeds.}
    \label{fig:example}
    \vspace{-1.0em}
\end{wrapfigure}
The ability to revise its harness makes the agent more adaptive, but the agent must still learn two behaviors: when and how to revise its harness, and how to act well under the revised harness. These behaviors depend on each other, and during training, each changes the conditions under which the other is learned. As the model's capabilities and strategies improve, a harness that worked well for an earlier version of the model can become less effective \citep{yu2026co}. Conversely, as the agent's revision behavior changes, so do the harnesses under which it learns to act.

Figure~\ref{fig:example} illustrates why the harness and execution must improve together, using a task from AppWorld \citep{appworld-acl24}, a benchmark in which agents complete everyday digital tasks by writing code that calls the APIs of simulated apps such as a file system, email, and a music player. The agent must reorganize meeting files: for example, \texttt{.../2023-apr-03\_\_slides.ppt} should be moved to \texttt{.../slides/2023-apr-03.ppt}, which requires taking the date and document name from the filename rather than from the full path. Starting from the same point in an episode, we combine the harness produced by the agent and its subsequent execution, each taken from before training ($H_0$, $M_0$) or after training with our method ($H_1$, $M_1$). Before training, the harness tells the agent to build destination paths from the absolute base directory; after training, it states that the date field must not contain folder names. With $H_0$ and $M_0$, the agent takes the date from the full source path and builds a malformed destination. Improving only the harness does not fix the error: under $H_1$, $M_0$ merely strips extra slashes and still includes folder names in the date. Improving only the execution also fails: under $H_0$, $M_1$ switches to a path-building function but still passes in the wrong date. Only when both are improved does the agent succeed, with $M_1$ using $H_1$ to isolate the filename before extracting its fields. A better harness therefore does not automatically lead to better actions, and better execution can still fail when the harness points it in the wrong direction.

Existing work has largely improved one side while holding the other fixed (see Appendix~\ref{app:related_work} for a detailed discussion). Harness-engineering methods refine the harness around a given model \citep{zhang2026agentic,chen2026failed,lee2026metaharness}, while agent RL typically trains the model to act under a fixed harness \citep{chen2025reinforcement,jiang2026harness,peng2026hiper}. As the example above shows, improving only one side can leave the agent's errors unresolved. This leads to our research question: \emph{how can an agent jointly learn to improve its own harness and to act well under it?}

To answer this question, we propose \textbf{\methodname} (\underline{LE}arn to \underline{A}ct and \underline{H}arness), a framework for \textbf{jointly training an LLM agent to act and revise its harness}. In \methodname, harness revision is part of the agent's decision process: the agent learns when and how to revise its harness, and how to act well under the revised harness. Both behaviors are trained toward the same task objective. A revision is judged by how well the agent performs after making it, and the agent learns to act under the harnesses its own revisions produce.

\begin{figure}[t]
    \centering
    \includegraphics[width=\linewidth]{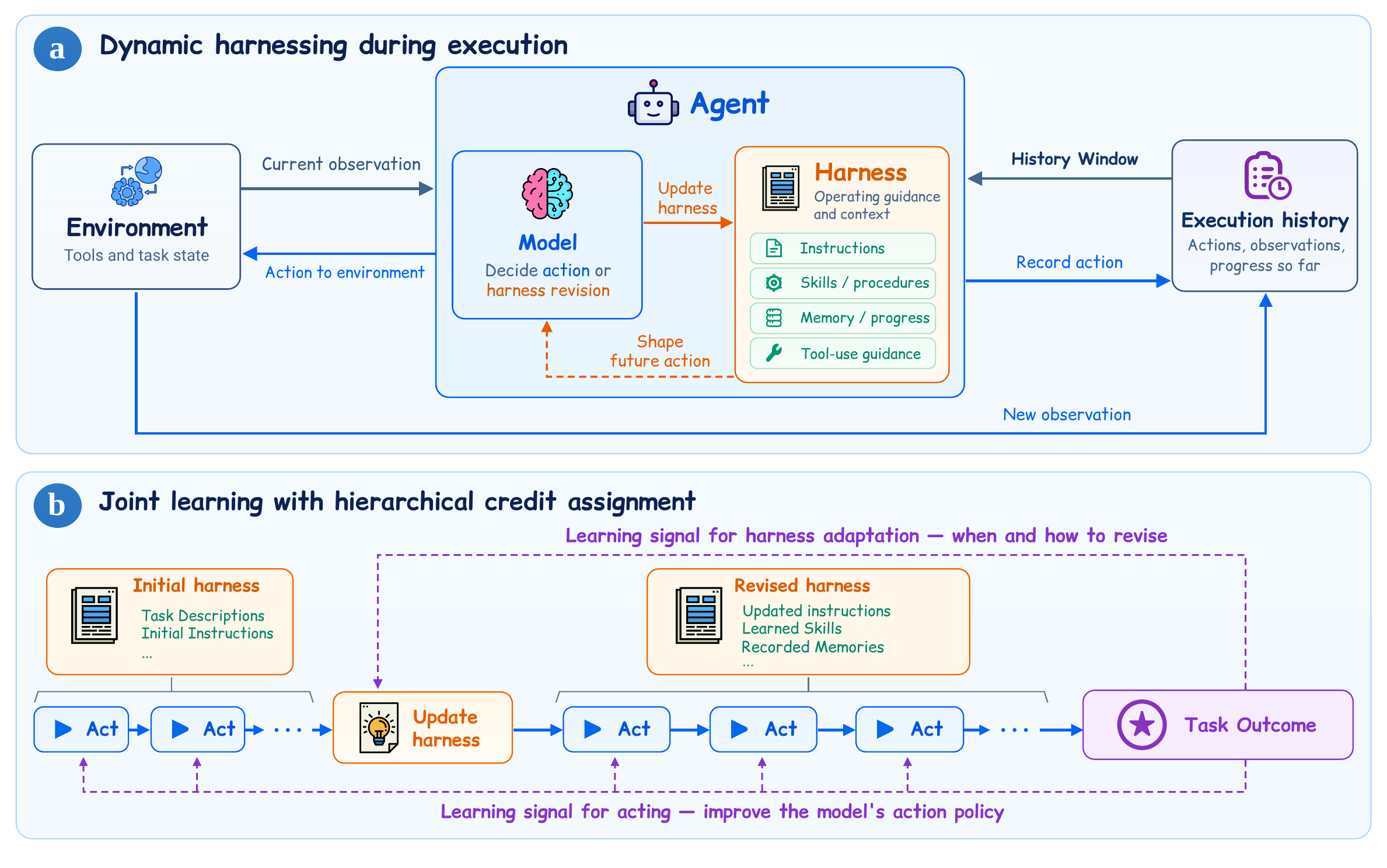}
    \vspace{-8mm}
    \caption{Overview of \methodname. (a) During execution, the agent can either act in the environment or revise its episode-local harness based on the interaction history; the revised harness then conditions subsequent actions. (b) \methodname jointly learns harness revision and execution with hierarchical credit assignment: revisions receive credit through the downstream behavior they induce, while environment actions are optimized relative to the harness context under which they are taken.
}
    \label{fig:main}
    \vspace{-17pt}
\end{figure}
Jointly learning the two behaviors poses a credit-assignment challenge: a revision receives no direct reward, and its value is realized only through later actions. Since each revision remains in effect until the next, the agent's decisions have a natural hierarchical structure in which each revision sets the context for a sequence of environment actions. Standard flat RL ignores this structure by treating revisions and actions alike, and in our experiments it yields only limited and inconsistent gains over training under a fixed harness (Sec.~\ref{subsec:results}). We therefore train \methodname with \textbf{hierarchical reinforcement learning} (Figure~\ref{fig:main}), using separate but coupled credit signals: a revision is credited for the execution it enables, while each environment action is judged relative to what is expected under the current harness.

We evaluate \methodname on three interactive environments spanning household tasks, digital assistance, and medical reasoning. \methodname outperforms the strongest RL-trained baseline by 6.43 points on ALFWorld~\citep{shridhar2021alfworld}, 3.58 points on AppWorld Test-Normal, and 4.16 points on MedAgentGym~\citep{xu2026medagentgym}. Our experiments further show that allowing agents to revise their harness improves performance even with frozen model weights. When revision and execution are trained jointly, hierarchical credit assignment yields substantially stronger gains than flat RL. We also observe that the two behaviors co-adapt during training. Harness revisions become more relevant and actionable, and the agent makes greater task progress after revising its harness. Furthermore, we find that \emph{harness engineering and learning harness adaptation are complementary}, as even under a sophisticated harness system such as Deep Agents~\citep{langchain2026deepagents}, LEAH is still able to substantially improve the performance as well as the harness adaptation (Appendix~\ref{app:deepagents}).

Our main contributions are as follows:
\begin{itemize}[leftmargin=*, noitemsep]
\item \textbf{Joint learning of harness revision and execution.}
We introduce \methodname, a framework that trains an LLM agent to decide when and how to revise its harness during execution and to act well under the revised harness, optimizing both behaviors toward the same task objective.

\item \textbf{Hierarchical credit assignment for joint learning.}
We identify the hierarchical structure created by persistent harness revisions and develop a hierarchical RL method that assigns separate but coupled credit to revisions and to the actions taken under them.

\item \textbf{Empirical evaluation and analysis.}
Across ALFWorld, AppWorld, and MedAgentGym, \methodname consistently outperforms execution-only and flat joint-training baselines. Our analyses further show the benefit of revising the harness during execution and how revision and execution co-adapt during training.

\end{itemize}

\vspace{-15pt}
\section{Preliminaries}
\label{sec:background}

\subsection{Language-Model Agents and Harnesses}
\label{subsec:lm_agents_and_harnesses}
An LLM agent interacts with an environment in a closed loop through a language model with parameters~$\theta$ and its surrounding harness~$\mathcal{H}$. The term \emph{harness} has been used broadly to cover the mechanisms and guidance surrounding the model, including context construction, memory, tools, reusable skills, and other runtime components \citep{karten2026continual,lee2026metaharness}.
\vspace{-10pt}
\subsection{Environment and Interaction}
\label{subsec:environment_and_interaction_history}
Let $x\sim p_{\mathcal{X}}$ denote a task drawn from a fixed task distribution. Each task defines a finite-horizon partially observable environment with action space $\mathcal{A}$, observation space $\mathcal{O}$, horizon $T$, and discount factor $\gamma\in(0,1]$. At step $t$, the agent receives an observation $o_t\in\mathcal{O}$, selects an environment action $a_t\in\mathcal{A}$, and receives a task reward $r_t$ together with the next observation $o_{t+1}$.

The agent's decisions at each step are conditioned on the observable history and task description
\begin{equation}
    h_t
    =
    \left(
        x,o_0,a_0,o_1,\ldots,a_{t-1},o_t
    \right).
    \label{eq:interaction_history}
\end{equation}
Observations include environment feedback such as tool outputs, execution results, and error messages. Under a fixed model and harness, the agent selects
\begin{equation}
    a_t
    \sim
    \pi_{\theta}(\cdot\mid h_t, \mathcal{H}).
    \label{eq:static_agent_policy}
\end{equation}

We denote the resulting episode trajectory by
\begin{equation}
    \xi
    =
    \left(
        o_0,a_0,r_0,o_1,\ldots,a_{T-1},r_{T-1},o_T
    \right).
    \label{eq:episode_trajectory}
\end{equation}
\subsection{Model and Harness Optimization}
\label{subsec:model_and_harness_opt}
Let $p_{\theta,\mathcal{H}}(\xi\mid x)$ denote the trajectory distribution induced by the agent policy and the task environment, including its initial conditions and dynamics. The task return is
\begin{equation}
    R_x(\xi)
    =
    \sum_{t=0}^{T-1}\gamma^t r_t,
    \label{eq:task_return}
\end{equation}
and the objective for the model--harness pair is
\begin{equation}
    J(\theta,\mathcal{H})
    =
    \mathbb{E}_{
        x \sim p_{\mathcal{X}}, \
        \xi \sim p_{\theta,\mathcal{H}}(\cdot \mid x)
    }
    \left[R_x(\xi)\right].
    \label{eq:model_harness_objective}
\end{equation}

Model optimization, such as agent RL, varies $\theta$ under a fixed harness, maximizing $J(\theta,\bar{\mathcal{H}})$; harness optimization, such as harness engineering, varies $\mathcal{H}$ for a fixed model, maximizing $J(\bar\theta,\mathcal{H})$. Here, $\bar\theta$ and $\bar{\mathcal{H}}$ denote fixed choices of the corresponding components. Viewing the agent as an integrated system instead suggests optimizing the model--harness pair jointly:
\begin{equation}
    \max_{\theta,\mathcal{H}} J(\theta,\mathcal{H}).
    \label{eq:joint_model_harness_objective}
\end{equation}
Directly optimizing this objective is difficult because $\theta$ and $\mathcal{H}$ are different kinds of objects: $\theta$ consists of continuous model parameters, whereas $\mathcal{H}$ is expressed through discrete, textual specifications such as instructions, skills, and code. Model and harness optimization therefore do not share a natural update mechanism. The formulation also treats $\mathcal{H}$ as fixed throughout an episode, whereas, as motivated in Sec.~\ref{sec:intro}, the harness an agent needs can change as execution unfolds.

We address both issues by letting the agent revise its own harness during execution. Revisions then become decisions of the agent's policy, so the harness, like the actions taken under it, is shaped by learnable parameters and can be optimized toward the same task objective. We formalize this execution-time harness revision next.
\section{Harness Revision During Execution}
\label{sec:harness_revision}
We generalize the fixed-harness formulation by allowing the agent to revise part of its harness during execution. Each episode begins from a common base harness and an empty editable state. At each step, the agent either acts directly under its current harness or, based on the interaction history, decides to revise the harness and then acts under the revised version. Revisions persist within the episode but are reset between episodes; what transfers across tasks is the learned revision behavior rather than the edited content itself.

Formally, we decompose the harness into a fixed base component $\mathcal{H}_{\mathrm{base}}$ and episode-local editable content $c_t$, initialized as $c_0=\varnothing$ at the start of each episode. The harness active at step $t$ is $\mathcal{H}_t=\mathcal{H}_{\mathrm{base}}\oplus c_t$, where $\oplus$ is a deterministic operator that incorporates the editable content into the base harness. In our main experiments with ReAct, $c_t$ contains textual memory, skills, and additional instructions (Fig.~\ref{prompt:alfworld_environment_action}). Revisions cannot modify the environment, action semantics, reward, or success criteria.

Let $\mathcal{Z}$ denote the space of admissible revisions. Each revision $z\in\mathcal{Z}$ is a single atomic edit to one entry of the editable content: it adds a new entry (\textsc{Add}), modifies an existing entry (\textsc{Edit}), or deletes an existing entry (\textsc{Delete}), together with any text the operation requires. We also introduce a null revision $\bot\notin\mathcal{Z}$, which leaves the harness unchanged, and define $\overline{\mathcal{Z}}=\mathcal{Z}\cup\{\bot\}$.

At each step, the agent first decides, under the current harness $\mathcal{H}_t$, whether to revise it; we denote this decision by $d_t\in\{0,1\}$. If $d_t=1$, the agent then writes a revision $z_t\in\overline{\mathcal{Z}}$, which may still be $\bot$ if it finds that no edit is needed. If $d_t=0$, the harness is left unchanged and $z_t=\bot$. The harness-revision policy $\pi_{\phi}^{\mathrm{rev}}(d_t,z_t\mid h_t,\mathcal{H}_t)$ covers both the decision to revise and the revision written after it, where $\phi$ denotes the parameters governing harness revision.

Let $c_t^{+}=U(c_t,z_t)$ denote the editable content after applying $z_t$, where $U$ is a deterministic update operator with $U(c_t,\bot)=c_t$. The resulting harness is
\begin{equation}
    \mathcal{H}_t^{+}
    =
    \mathcal{H}_{\mathrm{base}} \oplus c_t^{+}.
    \label{eq:revised_harness}
\end{equation}
The execution policy then selects an environment action conditioned
on the resulting harness,
\begin{equation}
    a_t
    \sim
    \pi_{\theta}^{\mathrm{exec}}
    \left(
        \cdot
        \mid
        h_t,\mathcal{H}_t^{+}
    \right),
    \label{eq:execution_policy}
\end{equation}
where $\theta$ denotes the parameters governing task execution. After the environment transition, the revised editable state persists to the next step:
\begin{equation}
    c_{t+1}=c_t^{+},
    \qquad
    \mathcal{H}_{t+1}
    =
    \mathcal{H}_{\mathrm{base}}\oplus c_{t+1}
    =
    \mathcal{H}_t^{+}.
    \label{eq:harness_persistence}
\end{equation}
Revision and execution are therefore coupled through the active harness. Within a step, the revision determines the context in which the action is generated:
\begin{equation}
    p_{\theta,\phi}
    \left(
        d_t,z_t,a_t
        \mid
        h_t,\mathcal{H}_t
    \right)
    =
    \pi_{\phi}^{\mathrm{rev}}
    \left(
        d_t,z_t
        \mid
        h_t,\mathcal{H}_t
    \right)
    \pi_{\theta}^{\mathrm{exec}}
    \left(
        a_t
        \mid
        h_t,\mathcal{H}_t^{+}
    \right).
    \label{eq:coupled_policy}
\end{equation}
When $d_t=0$, $\mathcal{H}_t^{+}=\mathcal{H}_t$, and the decision not to revise and the action $a_t$ come from a single generation: the agent's first output at each step is either an environment action or a decision to revise (Fig.~\ref{fig:main}(a); prompt in Fig.~\ref{prompt:alfworld_act_or_revise}), and Eq.~\ref{eq:coupled_policy} factorizes the probability of that output. A step without a revision therefore takes one generation, and a step with a revision takes three: deciding to revise, writing the revision (Fig.~\ref{prompt:alfworld_harness_revision}), and acting under the revised harness (Fig.~\ref{prompt:alfworld_environment_action}). For brevity, we write $\pi_{\phi}^{\mathrm{rev}}(z_t\mid h_t,\mathcal{H}_t)$ in the rest of the paper, leaving $d_t$ implicit.
Across steps, the feedback produced by these actions indicates whether the current harness remains useful and how it might be revised, so revision and execution form a closed feedback loop.

The two policies need not have separate parameters: they may share some or all of the same model parameters and remain distinct through their conditioning contexts and output spaces. In our experiments (Sec.~\ref{sec:experiments}), both are instantiated by the same LLM.

\section{Jointly Learning to Act and Revise the Harness}
\label{sec:learning_harness_revision}
\subsection{Learning Objective}
\label{subsec:learning_objective}

To jointly optimize the agent's harness-revision policy $\pi_\phi^{\mathrm{rev}}$ and execution policy $\pi_\theta^{\mathrm{exec}}$, we retain the task-return objective in Eq.~\ref{eq:model_harness_objective}. The difference is that the active harness now evolves under a revision policy rather than remaining fixed throughout the episode:
\begin{equation}
    J(\theta,\phi)
    =
    \mathbb{E}_{
        x\sim p_{\mathcal X},\,
        \xi\sim p_{\theta,\phi}(\cdot\mid x)
    }
    \left[
        R_x(\xi)
    \right],
    \label{eq:joint_revision_execution_objective}
\end{equation}
where $p_{\theta,\phi}(\xi\mid x)$ denotes the trajectory distribution induced by both policies together with the task environment.

This objective can in principle be optimized directly using standard policy-gradient methods such as PPO~\citep{schulman2017proximal} or GRPO~\citep{shao2024deepseekmath}. The challenge lies in how revision and execution contribute to task return. An environment action directly interacts with the task environment, whereas a harness revision modifies the guidance used to generate multiple subsequent actions. Once established, the resulting harness remains active until another revision or episode termination. A revision can therefore influence an interval of execution rather than only the immediately following action. Moreover, the value of this persistent guidance depends on the execution policy's ability to exploit it, while the revision policy determines the harness contexts under which execution is performed and learned. Flat joint training updates both behaviors from task feedback, but does not explicitly organize credit around the execution supported by each persistent harness and its dependence on revision. Indeed, our results in Sec.~\ref{subsec:results} and~\ref{subsec:coadapt} show that flat joint training yields weaker task performance and weaker behavioral coordination between harness and execution.

Motivated by the limitations of flat RL, we seek to exploit this persistent and interdependent structure through \textit{hierarchical reinforcement learning}. We construct distinct but coupled learning signals for execution and harness revision: execution under a harness provides feedback for learning its revision, while the value of subsequent revision informs the evaluation of execution. Next, we formalize this credit-assignment mechanism.

\subsection{Hierarchical Credit Assignment}
\label{subsec:hierarchical_credit_assignment}
We begin from the two decision points induced by each revision--execution step. A revision first transforms the current harness $\mathcal{H}_t$ into the resulting harness $\mathcal{H}_t^{+}$, after which the agent acts under the resulting context. This gives two points at which the expected downstream task return can be evaluated: before revision and after revision. We present the high-level idea of advantage estimation for each decision here and defer the full derivation to Appendix~\ref{app:credit_derivation}.

Let $V^{\mathrm{rev}}(h_t,\mathcal{H}_t)$ denote the expected remaining task return before the revision decision, and let $V^{\mathrm{exec}}(h_t,\mathcal{H}_t^{+})$ denote the expected remaining return once the resulting harness has been established.
We assign revision credit according to
\begin{equation}
    A_t^{\mathrm{rev}}
    =
    V^{\mathrm{exec}}
    (h_t,\mathcal{H}_t^{+})
    -
    V^{\mathrm{rev}}
    (h_t,\mathcal{H}_t),
    \label{eq:revision_advantage}
\end{equation}
so that a revision decision is reinforced when it moves the agent
to a more valuable execution context.

Execution credit is defined relative to the harness established by the revision decision. Once $\mathcal{H}_t^{+}$ is fixed, the environment action $a_t$ affects the task environment, producing the immediate reward $r_t$ and the next interaction history $h_{t+1}$. The system then arrives at the next pre-revision decision point $(h_{t+1},\mathcal{H}_{t+1})$. We use the following one-step execution credit signal
\begin{equation}
    A_t^{\mathrm{exec}}
    =
    r_t
    +
    \gamma
    V^{\mathrm{rev}}
    (h_{t+1},\mathcal{H}_{t+1})
    -
    V^{\mathrm{exec}}
    (h_t,\mathcal{H}_t^{+})
    \label{eq:exec_advantage}
\end{equation}
to measure whether the selected environment action yields greater downstream task value than expected under the harness context established by the revision decision.

We refer to this scheme as \emph{hierarchical} credit assignment because it follows the two-level structure of the revision--execution process: an applied edit persists and conditions all subsequent actions until it is changed, and a revision receives no reward of its own. Revisions are therefore credited only through the execution context they create, while each action is credited relative to the harness under which it is taken. The two credit signals are also \emph{coupled}: revision credit is defined through the value of the post-revision execution context, while execution credit bootstraps from the value of the next revision decision point, so each signal depends on the value function at the other decision point. This mirrors the underlying interaction: revision changes the conditions for execution, and execution determines the state from which the next revision decision is made.

\subsection{Hierarchical Policy Optimization}
\label{subsec:hierarchical_policy_optimization}

Let $\omega$ collect the distinct trainable parameters of both policies.
The gradient of the joint objective in Eq.~\ref{eq:joint_revision_execution_objective} is
\begin{equation}
    \nabla_\omega J
    =
    \mathbb{E}\!\left[
        \sum_{t=0}^{T-1}\gamma^t
        \left(
        \begin{aligned}
            &\nabla_\omega \log \pi_\phi^{\mathrm{rev}}
            (z_t \mid h_t,\mathcal{H}_t)\, A_t^{\mathrm{rev}} \\
            &{}+ \nabla_\omega \log \pi_\theta^{\mathrm{exec}}
            (a_t \mid h_t,\mathcal{H}_t^{+})\, A_t^{\mathrm{exec}}
        \end{aligned}
        \right)
    \right].
    \label{eq:hierarchical_policy_gradient}
\end{equation}
Both terms carry the same discount factor $\gamma^t$ because revising
the harness does not advance environment time. When the policies
share parameters, both terms contribute to the gradient of those
parameters, each weighted by its own advantage.

In practice, we estimate $V^{\mathrm{rev}}$ and $V^{\mathrm{exec}}$
using a single critic with two value heads. We compute coupled
generalized advantage estimates~\citep{schulman2015high} and use them
to update the policies with a clipped PPO objective~\citep{schulman2017proximal}.
Appendix~\ref{app:pg_derivation} derives Eq.~\ref{eq:hierarchical_policy_gradient}.
Appendix~\ref{app:training_algorithm} details the estimator, critic,
and training procedure.
\section{Experiments}
\label{sec:experiments}
In this section, we present the empirical results of \methodname across three interactive agent environments spanning distinct domains: ALFWorld \citep{shridhar2021alfworld} for simulated household tasks, AppWorld \citep{appworld-acl24} for digital assistance with applications and APIs, and MedAgentGym \citep{xu2026medagentgym} for interactive medical reasoning and coding. Our experiments are organized around three questions. First, we ask whether allowing harness revision during execution, as formulated in Sec.~\ref{sec:harness_revision}, improves agent performance at inference time. Second, we study whether jointly learning harness revision and execution further improves performance over inference-time revision alone. Third, we examine whether hierarchical credit assignment improves joint learning over standard flat RL and leads to better coordination between revision and execution.
\begin{table*}[t]
\centering
\caption{
\textbf{Performance of \methodname}. We report success rate on validation set for ALFWorld, Task-Goal-Completion (TGC) on test-normal and test-challenge for AppWorld, and category-wise and average success rates for MedAgentGym. The upper panel evaluates frozen base models at inference time, the middle panel evaluates closed-source models, and the lower panel compares performance after training. ``--'' denotes not applicable or not evaluated.
}
\label{tab:main_table}
\setlength{\tabcolsep}{6pt}
\renewcommand{\arraystretch}{1.12}

\resizebox{\linewidth}{!}{
\begin{tabular}{lc|cc|cccc}
\toprule
\multirow{2}{*}{\textbf{Method}}
& \multicolumn{1}{c|}{\textbf{ALFWorld}}
& \multicolumn{2}{c|}{\textbf{AppWorld(\%)}}
& \multicolumn{4}{c}{\textbf{MedAgentGym(\%)}} \\

& \multicolumn{1}{c}{SR (\%) $\uparrow$}
& \multicolumn{1}{c}{Test-N $\uparrow$}
& \multicolumn{1}{c|}{Test-C $\uparrow$}
& \multicolumn{1}{c}{MedCalcBench $\uparrow$}
& \multicolumn{1}{c}{BioCoder $\uparrow$}
& \multicolumn{1}{c}{NPowerAI $\uparrow$}
& \multicolumn{1}{c}{Avg. $\uparrow$}\\
\midrule

\multicolumn{8}{l}{\textit{Base Model (Frozen Weights)}} \\
ReAct
    & 41.42
    & 22.02
    & 11.75
    & 31.25 & 18.75 & 28.13 & 26.04 \\

Periodic Revision (T=3)
    & 37.10
    & 29.17
    & 15.11
    & 37.50 & 18.75 & 31.25 & 29.17\\

Periodic Revision (T=5)
    & 42.90
    & 28.57
    & 15.59
    & 34.38 & 21.88 & 31.25 & 29.17\\

Periodic Revision (T=10)
    & 39.30
    & 30.36
    & 17.03
    & 28.13 & 21.88 & 28.13 & 26.04\\

Periodic Revision (T=20)
    & 42.14
    & 29.76
    & 17.27
    & -- & -- & -- & -- \\

On-Demand Revision
    & 45.00
    & 31.55
    & 17.75
    & 37.50 &  18.75 & 40.63 & 32.29 \\

\midrule
\multicolumn{8}{l}{\textit{Closed-source Models}} \\
GPT-5.4 (ReAct)
    & 70.95
    & 71.43
    & --
    & 87.50 & 75.00 & 59.38 & 73.96 \\

GPT-5.4 (On-Demand Revision)
    & 78.57
    & \underline{73.21}
    & --
    & 90.63 & 75.00 & 62.50 & 76.04 \\

GPT-5.6-Sol (ReAct)
    & \underline{90.95}
    & 67.86
    & --
    & 87.50 & \textbf{81.25} & 62.50 & \textbf{77.08} \\

GPT-5.6-Sol (On-Demand Revision)
    & 90.71
    & \textbf{73.21}
    & --
    & \underline{90.63} & \underline{78.13} & 59.38 & 76.04 \\

\midrule

\multicolumn{8}{l}{\textit{RL Trained Agents}} \\
ReAct + GRPO
    & 88.57
    & 58.33
    & 30.22
    & 81.25 & 53.13 & \underline{81.25} & 71.88 \\

On-Demand Revision + GRPO
    & 90.00
    & 61.90
    & \underline{33.09}
    & 84.38 & 53.13 & 71.88 & 69.79 \\

\methodname
    & \textbf{96.43}
    & 65.48
    & \textbf{35.97}
    & \textbf{90.63} & 56.25 & \textbf{81.25} & \underline{76.04} \\

\bottomrule
\end{tabular}
}
\vspace{-3mm}
\end{table*}
\vspace{-5pt}
\subsection{Experiment Setup}
\vspace{-5pt}
\textbf{Tasks.}
We train and evaluate \methodname separately on ALFWorld, AppWorld, and MedAgentGym. For ALFWorld, we follow the training and evaluation splits of \citet{feng2026group}. For AppWorld, we use the training split provided by the environment for training and evaluate on the Test-Normal (Test-N) and Test-Challenge (Test-C) task sets. For MedAgentGym, due to the scale and computational cost of the full benchmark, we focus on three task categories: MedCalcBench, BioCoder, and NPowerAI. We jointly train a single agent on the combined training sets from these three categories and evaluate it on sampled subsets from the corresponding evaluation sets.

\textbf{Baselines.}
We compare \methodname against both inference-time and learning-based baselines. For inference-time evaluation with frozen model weights, we consider \textit{ReAct}, which uses a fixed minimal harness throughout execution, and \textit{Periodic Revision}, which invokes a harness revision every $T$ environment steps. We evaluate periodic schedules with $T\in\{3,5,10,20\}$ and compare them with \textit{On-Demand Revision},
corresponding to the execution-time revision mechanism introduced in Sec.~\ref{sec:harness_revision}, where the agent decides whether to revise its harness based on the execution trajectory. We also report the performance of strong closed-source models on these environments as reference.

For learning-based comparisons, we include \textit{ReAct + GRPO}, which trains execution under a fixed minimal harness, and \textit{Joint GRPO (On-Demand Revision + GRPO)}, which uses the same on-demand revision mechanism as \methodname and trains harness revision and execution jointly with GRPO, assigning each trajectory's group-relative advantage to all of its revision and action tokens. In RQ3, we also include flat PPO baselines (Appendix~\ref{app:ppo_baselines}). We compare them with \methodname, which uses hierarchical credit assignment to distinguish the contributions of harness revisions and environment actions.
\textbf{Implementation.}
We use Qwen3.5-9B \citep{qwen3.5} as the base model for ALFWorld and AppWorld, and Qwen2.5-7B-Instruct \citep{qwen2.5} for MedAgentGym. Unless otherwise specified, harness revision and execution share the same underlying LLM parameters. Within each environment, we match the rollout and training budgets across learning-based methods whenever applicable. All controlled comparisons are initialized from the same base model and use the same training tasks, evaluation protocol, and training hyperparameters, provided in Appendix~\ref{app:experiment_details}. The prompt templates for ReAct and On-Demand Harness Revision are given in Appendix~\ref{app:prompt}. Additional implementation details are provided in Appendix~\ref{app:implementation}.
\subsection{Experiment Results}
\label{subsec:results}
\paragraph{RQ1: Does harness revision during execution improve
inference-time agent performance?}
With frozen model weights, On-Demand Revision improves over ReAct by 3.6 pp on ALFWorld, 9.5 pp on AppWorld Test-N, and 6.25 pp on MedAgentGym (Table~\ref{tab:main_table}). On ALFWorld, it also outperforms all tested periodic schedules, indicating that model-controlled revision can be more effective than revision on a fixed schedule.

\begin{figure}[t]
    \centering

    \begin{subfigure}[t]{0.32\linewidth}
        \centering
        \includegraphics[width=\linewidth]{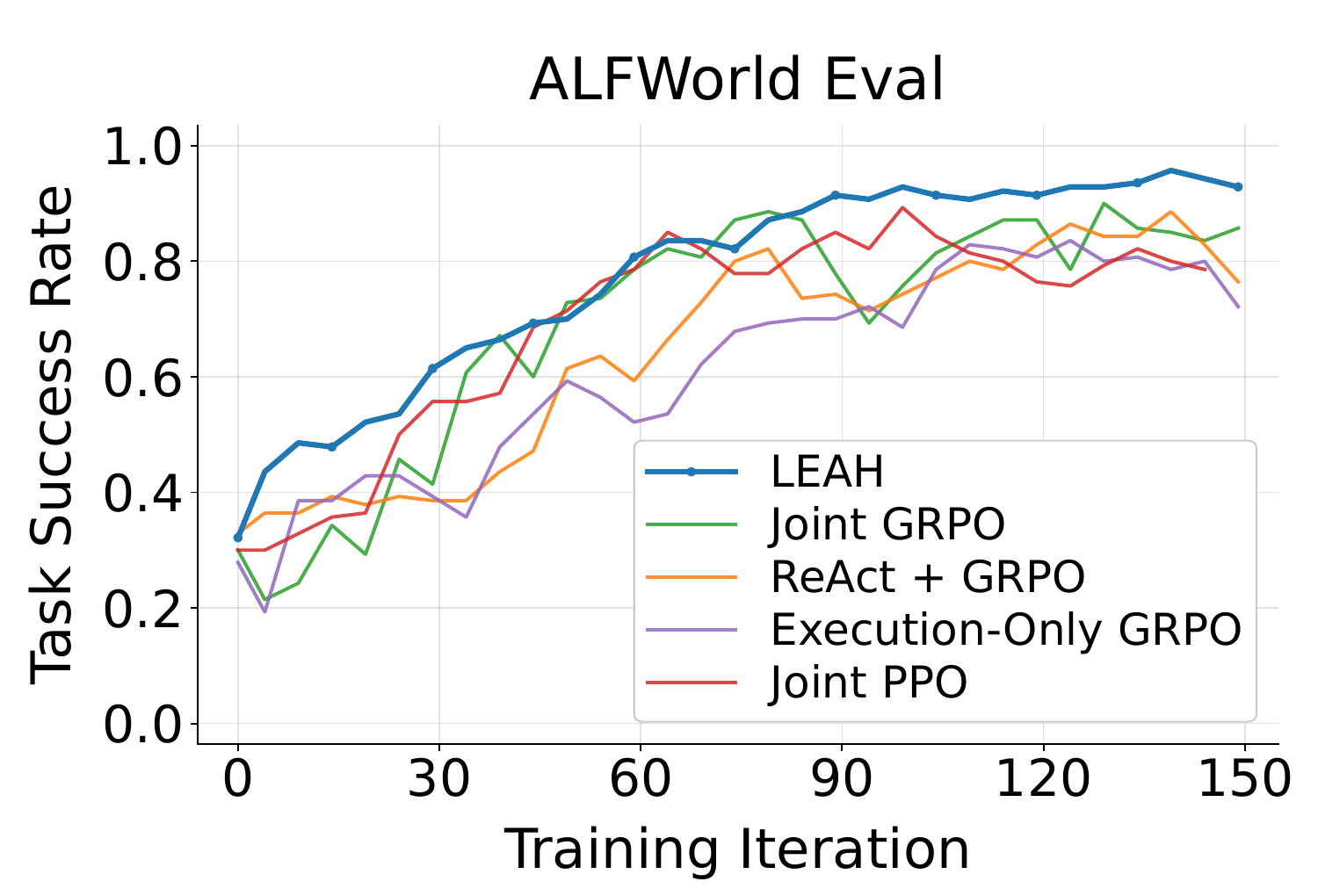}
        \caption{ALFWorld}
        \label{fig:learning_alfworld}
    \end{subfigure}
    \hfill
    \begin{subfigure}[t]{0.32\linewidth}
        \centering
        \includegraphics[width=\linewidth]{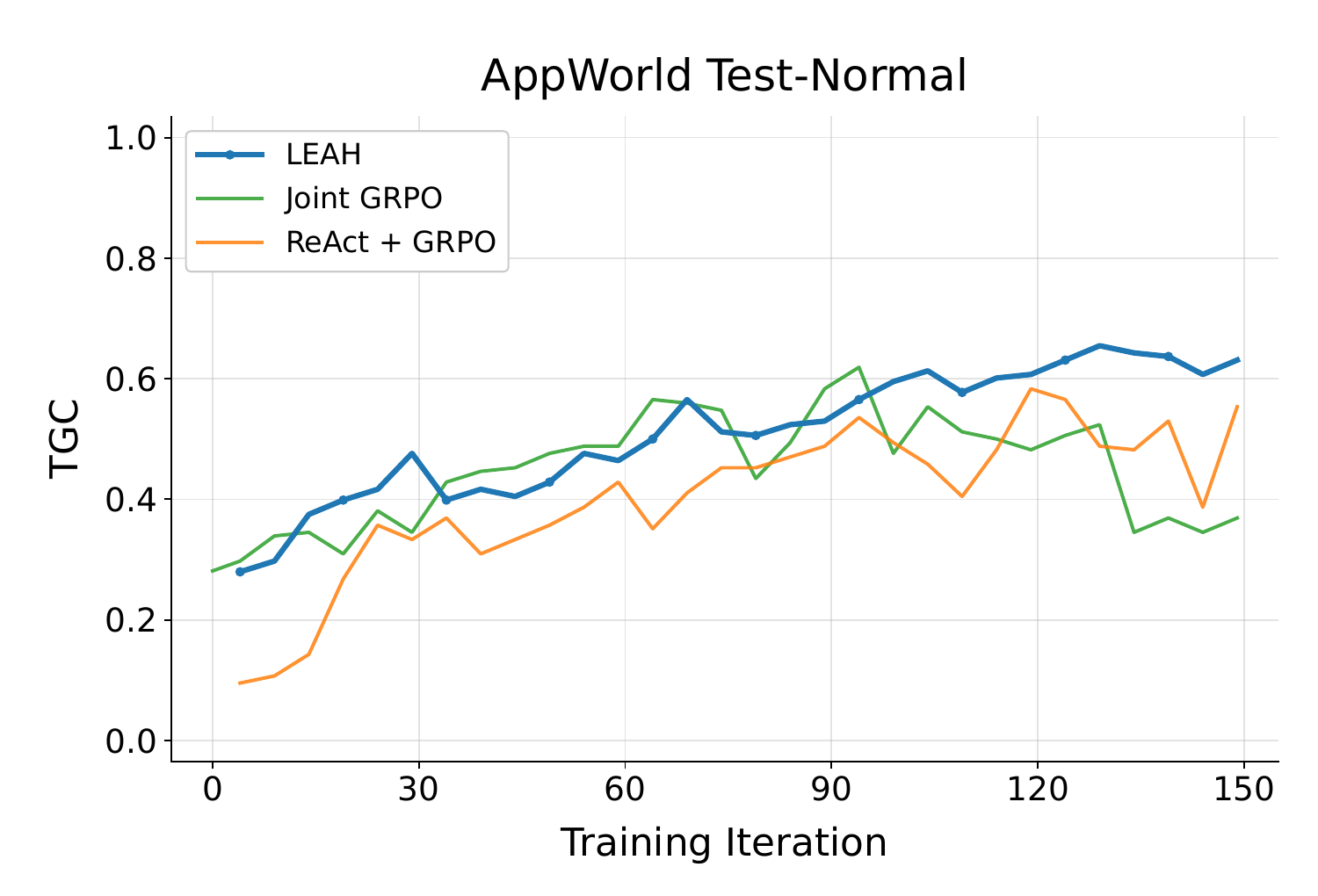}
        \caption{AppWorld}
        \label{fig:learning_appworld}
    \end{subfigure}
    \hfill
    \begin{subfigure}[t]{0.32\linewidth}
        \centering
        \includegraphics[width=\linewidth]{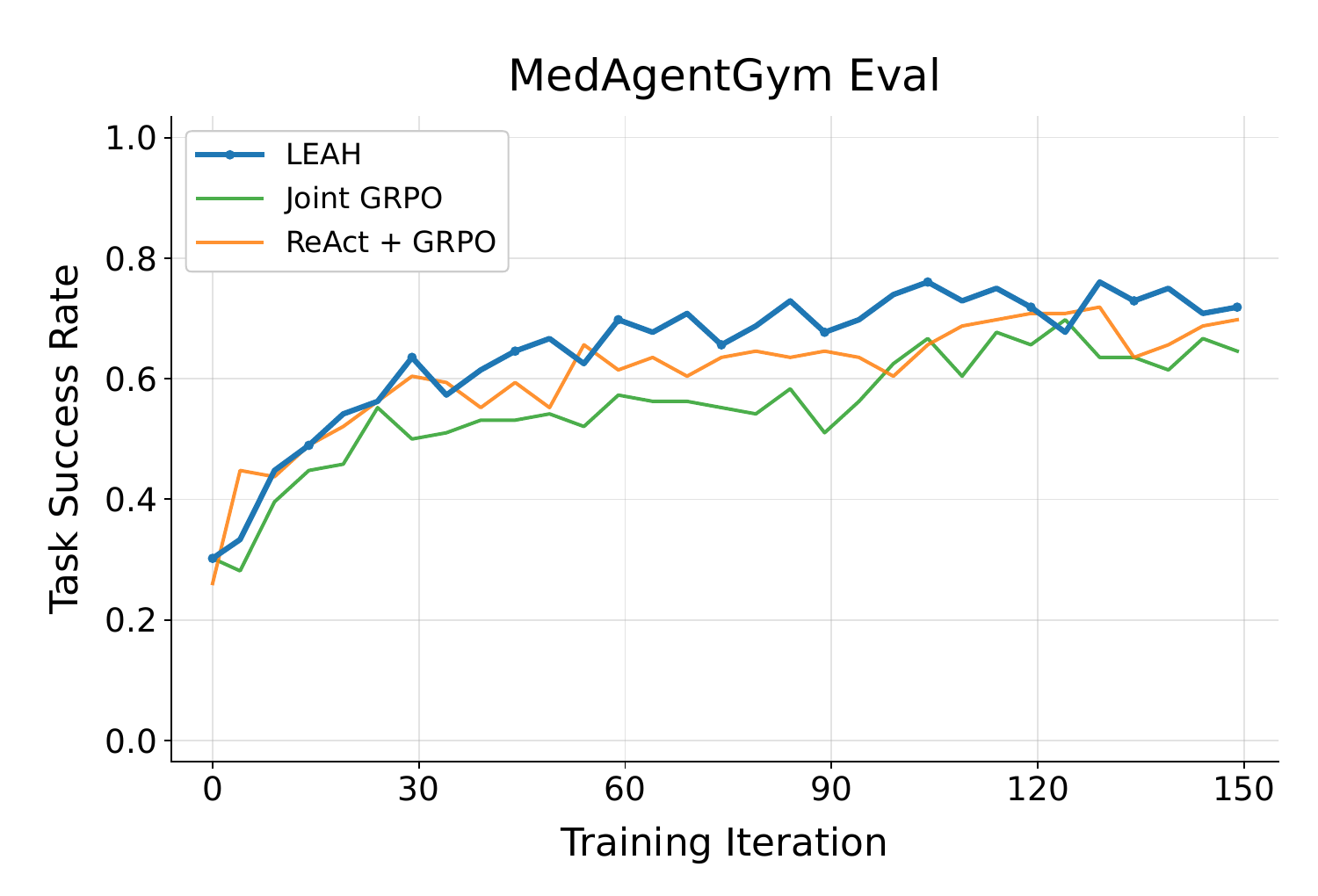}
        \caption{MedAgentGym}
        \label{fig:learning_medagentgym}
    \end{subfigure}

    \caption{
        \textbf{Learning curves on different environments.}
        We compare ReAct + GRPO, On-Demand Revision + GRPO, and
        \methodname with hierarchical credit assignment. On ALFWorld, we additionally include the execution-only variant to isolate the effect of jointly optimizing harness adaptation, and Joint PPO (On-Demand Revision + PPO).
    }
    \label{fig:learning_curves}
    \vspace{-3mm}
\end{figure}

\begin{table}[t]
\centering
\small
\setlength{\tabcolsep}{3.5pt}
\renewcommand{\arraystretch}{1.08}
\begin{minipage}[t]{0.44\linewidth}
\caption{\textbf{Joint optimization of acting and harness adaptation} on ALFWorld. Execution is trained with GRPO in all rows except \methodname.}
\label{tab:joint_learning}
\end{minipage}\hfill
\begin{minipage}[t]{0.54\linewidth}
\caption{\textbf{Comparison with flat PPO over training seeds.} Success rate (\%), mean $\pm$ std over three training seeds. On-Demand: On-Demand Revision.}
\label{tab:seeds}
\end{minipage}

\begin{minipage}[t]{0.44\linewidth}
\centering
\begin{tabular}{llc}
\toprule
\textbf{Setting}
& \textbf{Revision}
& \textbf{Success (\%)} \\
\midrule
ReAct & none & 88.57 \\
\midrule
On-Demand & frozen, base & 83.57 \\
On-Demand & frozen, trained & 87.86 \\
On-Demand & trained jointly & 90.00 \\
\midrule
\methodname & trained jointly & 96.43 \\
\bottomrule
\end{tabular}
\end{minipage}\hfill
\begin{minipage}[t]{0.54\linewidth}
\centering
\begin{tabular}{lcc}
\toprule
\textbf{Method} & \textbf{ALFWorld} & \textbf{MedAgentGym} \\
\midrule
ReAct + GRPO & $89.52\pm4.38$ & $72.40\pm1.70$ \\
On-Demand + GRPO & $90.48\pm1.87$ & $70.83\pm2.41$ \\
\midrule
ReAct + PPO & $89.05\pm2.63$ & $70.49\pm1.49$ \\
On-Demand + PPO & $90.23\pm3.21$ & $70.57\pm2.25$ \\
\midrule
\methodname & $\mathbf{95.95\pm2.36}$ & $\mathbf{78.21\pm2.45}$ \\
\bottomrule
\end{tabular}
\end{minipage}
\vspace{-3mm}
\end{table}
\paragraph{RQ2: Should harness revision and execution be learned jointly?}
We next investigate the effect of jointly training harness revision and execution, compared with training execution while keeping the model used for harness revision fixed. Table~\ref{tab:joint_learning} presents a controlled comparison on ALFWorld, where all GRPO variants use the same base model and training setup. To isolate the effect of joint training, we separately parameterize harness revision and execution in this ablation, so that revisions can come from a frozen model while the execution model is trained under the same budget. With revisions written by a frozen copy of the base model, training only execution achieves 83.57\%, below the 88.57\% achieved by ReAct, and the learning curves in Fig.~\ref{fig:learning_alfworld} (Execution-Only GRPO) further suggest that this setting is less stable than training ReAct. Because untrained revisions may interfere with execution, we also take revisions from a frozen copy of the jointly trained On-Demand Revision + GRPO model. These revisions raise success to 87.86\%, still not above ReAct: when only execution is trained, even revisions from a trained model do not help. Jointly training harness revision and execution improves success to 90.00\%, above both frozen-revision variants, and \methodname, which also trains both jointly but with hierarchical credit assignment, reaches 96.43\%. Revisions therefore help when execution is trained together with them, not merely because they are of trained quality.

\vspace{-10pt}
\paragraph{RQ3: Does Hierarchical Credit Assignment Improve Joint Learning?} Finally, we study whether explicitly accounting for the hierarchical structure of the revision--execution process improves learning. We first compare Joint GRPO with \methodname. As shown in the lower panel of Table~\ref{tab:main_table}, \methodname achieves 96.43\% on ALFWorld, compared with 90.0\% under flat GRPO, with similar improvements on AppWorld and MedAgentGym. To separate the effect of hierarchical credit assignment from the choice of RL algorithm, we additionally train two flat PPO baselines: ReAct + PPO, and On-Demand Revision + PPO (Joint PPO in Fig.~\ref{fig:learning_alfworld}). The latter trains the same revision--execution process as \methodname, with the same decision points, critic backbone, reward, and training budget, but with a single value head and standard GAE (Appendix~\ref{app:ppo_baselines}). Table~\ref{tab:seeds} reports all trained methods over three training seeds. Without hierarchical credit assignment, adding harness revision barely helps PPO: On-Demand Revision + PPO is within 1.2 points of ReAct + PPO on both benchmarks. \methodname outperforms it by 5.7 points on ALFWorld and 7.6 points on MedAgentGym, and outperforms the strongest baseline on each benchmark by 5.5 and 5.8 points, suggesting that the improvement comes from the hierarchical credit assignment rather than from the choice of optimizer or the critic alone. The learning curves further show that \methodname learns faster and more stably across environments and converges to higher final performance than the flat baselines. Notably, \methodname outperforms every closed-source model we evaluated on ALFWorld and is about 1 point behind the strongest on MedAgentGym. On AppWorld Test-N, it substantially narrows the gap between its base model and the strongest closed-source result from 51.2 to 7.7 points. These results suggest that jointly learning harness revision and execution with hierarchical credit assignment can substantially narrow, and in some settings overcome, the performance gap between smaller open-source agents and stronger closed-source models. Appendix~\ref{app:additional} further shows that these gains hold on unseen ALFWorld environments and with longer interaction histories, and reports training and inference costs.

We also evaluate \methodname with Deep Agents~\citep{langchain2026deepagents}, a harness with built-in planning, file-system tools, and automatic context compaction. On the 140 ALFWorld valid-seen tasks, enabling on-demand revision raises the success rate of the frozen Qwen3.5-9B model from 67.14\% to 76.43\%. After joint training with \methodname, the agent solves 138 of the 140 tasks (98.57\%, Appendix~\ref{app:deepagents}). These results suggest that \emph{harness engineering and learned harness adaptation are complementary}. For example, the trained agent added a runtime hook that prompts it to search elsewhere when the same inspection returns the same observation twice in a row.

To examine the behaviors learned by \methodname and whether harness
revision and execution become increasingly coordinated during training, we further analyze rollout trajectories across training iterations in Sec.~\ref{subsec:coadapt}.
\subsection{Co-Adaptation Analysis}
\label{subsec:coadapt}
\begin{figure}[t]
    \centering
    \includegraphics[width=0.6\linewidth]{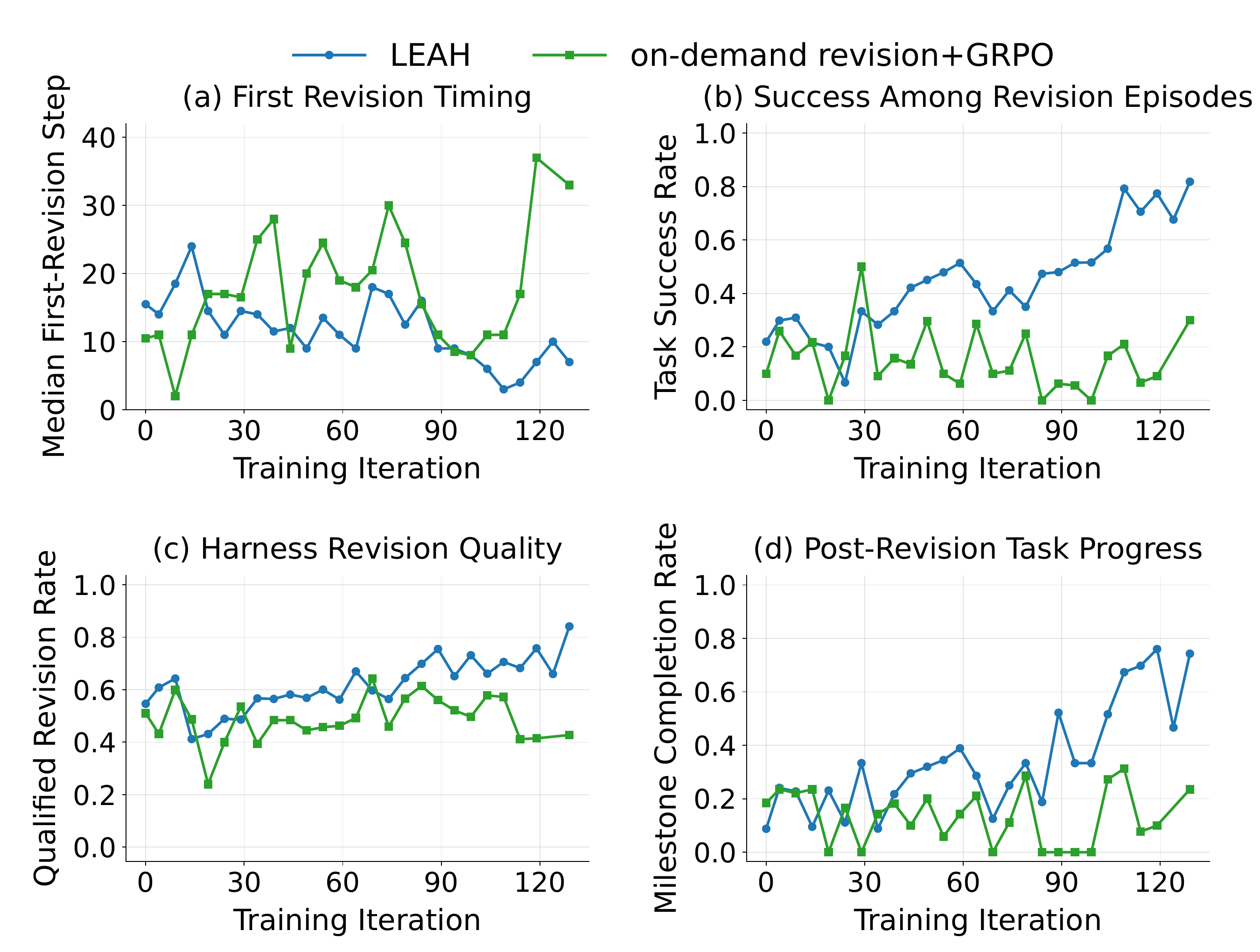}
    \caption{Behavioral trends of harness--execution co-adaptation in training}
    \label{fig:coadapt}
\end{figure}

To characterize how revision and execution evolve during learning, we analyze ALFWorld rollouts from LEAH and Joint GRPO. Figure~\ref{fig:coadapt} tracks four measures: first-revision timing, success among revision-containing episodes, revision quality, and post-revision milestone completion.
Concretely, we analyze three aspects of this interaction: \textit{when} the agent chooses to revise its harness, \textit{how} the quality of its revisions changes during training, and \textit{how} execution progresses following a revision. Together, these analyses probe for behavioral signatures of increasing coordination between harness revision and execution.

Figure~\ref{fig:coadapt} summarizes four behavioral measures tracked throughout training:
(a) the median step of the first harness revision,
(b) task success among episodes containing at least one revision,
(c) the fraction of revision content judged to be qualified by an LLM evaluator, and
(d) the fraction of eligible task milestones completed within five
environment actions after the first revision.

\paragraph{When to revise.}
After training, \methodname revises selectively. On the 140 ALFWorld evaluation tasks, it decides to revise on 54 of 1,632 environment steps (3.3\%), in 44 of the 140 episodes. In 53 of these 54 decisions, the revision changes the harness (46 \textsc{Add} and 7 \textsc{Edit}); only one leaves it unchanged. Since a revision persists, a few revisions shape many subsequent actions, and since a step without a revision takes a single generation (Sec.~\ref{sec:harness_revision}), \methodname averages only 1.07 generations per environment step (Appendix~\ref{app:cost}). Over training, in Fig.~\ref{fig:coadapt}(a), the first harness revision invocation under LEAH gradually shifts toward earlier stages of execution, whereas its timing under Joint GRPO remains substantially more variable. Earlier revision alone is not necessarily desirable; its value depends on whether the resulting harness supports successful execution. Fig.~\ref{fig:coadapt}(b) moreover reports task success among episodes containing at least one harness revision. Under LEAH, success among these episodes rises markedly over training, while Joint GRPO shows no comparable improvement. Taken together, these trends suggest LEAH increasingly integrates harness revision into successful execution: revisions occur earlier, while episodes containing revisions become more productive.
\paragraph{How to revise.}
Learning when to revise is useful only if the agent also learns what changes to make to its harness. Fig.~\ref{fig:coadapt}(c) tracks the fraction of revision content judged as qualified by an LLM-as-Judge, using the evaluation rubric provided in Appendix~\ref{app:judge_rubric}. A revision is considered qualified when its content is supported by the trajectory available before the revision, relevant to the current task, and actionable. The judge is blinded to subsequent execution and task outcomes. Under LEAH, the fraction of qualified revisions increases over training, whereas Joint GRPO does not exhibit a comparable sustained improvement. This suggests that hierarchical credit assignment improves not only when the agent revises its harness, but also the quality of the guidance it constructs from the execution context.
\vspace{-10pt}
\paragraph{How to act after revision.}
Finally, we examine whether execution becomes more productive after a harness revision. Fig.~\ref{fig:coadapt}(d) reports the fraction of eligible task milestones completed within five environment actions following the first harness revision, pooling target-object pickup and required transformation milestones. A milestone is considered eligible only if it had not already been completed before the revision. Under LEAH, post-revision milestone completion improves steadily over training, whereas Joint GRPO shows no comparable sustained trend. This provides action-level evidence that execution becomes increasingly effective at making concrete task progress under the harness contexts produced by revision, complementing the revision-quality analysis in Fig.~\ref{fig:coadapt}(c).
Together, these trends are consistent with increasing coordination between harness revision and execution under LEAH, a pattern not observed under Joint GRPO.
We also provide qualitative examples in Appendix~\ref{app:case_studies}.
\vspace{-10pt}
\section{Conclusion}
\vspace{-10pt}
We introduce LEAH, a framework that jointly trains an LLM agent to act and revise its harness during execution. LEAH treats harness revision as part of the agent's decision process and uses hierarchical credit assignment to separate revision and execution credit. Across ALFWorld, AppWorld, and MedAgentGym, LEAH outperforms execution-only and flat joint-training baselines, with analyses showing increasing coordination between revision and execution during training. These results support learning the model and harness as coupled components of a single agent system.

\clearpage
\section{AI Statement}
AI was used to polish paper writing, for retrieval of related work, and for implementation of scaffolding code. All texts and code are verified and proof-read by authors. We take responsibility for the final content of this work, including text, claims or artifacts produced with the aid of generative AI.

\section{Ethics Statement}
This work does not involve human subjects, user studies, or the collection of personal data. All experiments use publicly available benchmarks under their respective licenses. Closed-source models were accessed only for evaluation, through their official APIs and in accordance with the providers' terms of use.

Agents that revise their own harness raise the concern that revisions could bypass intended constraints or induce unintended behavior. In \methodname, the agent can revise only designated components of its episode-local harness. In our main experiments, these are skills, memory, and additional instructions. In Deep Agents, the agent can also adjust the history length and edit runtime hooks (Appendix~\ref{app:deepagents}). The base harness is fixed, and revisions cannot alter the environment, tools, action space, reward, or success criteria. Every revision is logged as explicit text that can be inspected, which makes adaptation easier to audit than changes encoded only in model weights. Optimizing revisions for task reward could nonetheless exploit weaknesses in benchmark success checkers, and in real-world deployments learned revisions could lead to unintended actions. We therefore recommend keeping safety-critical constraints in the fixed base harness, auditing revisions, and requiring human confirmation for irreversible actions.

\section{Reproducibility Statement}
Appendix~C documents the experimental setup, including models, rollout and training budgets, optimization and sampling hyperparameters, evaluation protocols, harness-revision constraints, prompt templates, and the LLM-judge rubric. Controlled comparisons use matched base models, training tasks, evaluation protocols, and training budgets whenever applicable. We plan to release the code in the near future.

\appendix

\section{Limitations}
Our study has several limitations. First, LEAH revises only episode-local harness content. We limit revisions to memory, skills, and additional instructions in the main experiments and explore changes to history length and runtime hooks only in Deep Agents on ALFWorld. Revisions are reset between episodes, so we do not study persistent harness evolution or whether useful revisions can transfer across tasks. Second, although we evaluate across three interactive environments, our experiments cover a limited set of model scales and task domains; in particular, the MedAgentGym evaluation uses three selected task categories rather than the full benchmark. Extending LEAH to persistent cross-episode adaptation, broader harness components, and larger-scale environments and models remains an important direction for future work.
\section{Related Work}
\label{app:related_work}
\paragraph{Harness engineering and adaptation.}
A growing line of work treats the harness surrounding an LLM as an optimization target rather than a fixed implementation detail. Agentic Context Engineering (ACE) evolves contextual guidance from execution experience, while methods such as SkillOpt optimize reusable skills and procedures available to the agent \citep{zhang2026agentic,yang2026skillopt}. Other work targets broader parts of the agent runtime. Meta-Harness uses an outer-loop coding agent to search over executable harnesses using accumulated evaluation results and execution traces \citep{lee2026metaharness}, while methods for diagnosing and repairing harness failures use failed trajectories to identify deficiencies in the surrounding agent system \citep{chen2026failed}. Continual Harness and EvoHarness-RL further study harness adaptation from online execution experience \citep{karten2026continual,ning2026evoharness}. Long-term memory systems further augment LLM agents with persistent, structured knowledge that can be retrieved and updated to support subsequent interactions \citep{xu2026hierarchical}.
\paragraph{Reinforcement learning for LLM agents.}
Reinforcement learning has become an increasingly important approach for training LLM agents on interactive and long-horizon tasks, where models must learn from delayed task outcomes while repeatedly incorporating environment feedback. Recent work develops both algorithmic and systems support for this setting, including memory-efficient PPO variants for stateful digital agents \citep{chen2025reinforcement}, group-based policy optimization for multi-turn agents \citep{feng2026group}, and RL methods that train agents together with state-externalizing harness mechanisms \citep{jiang2026harness}. RAGEN studies trajectory-level multi-turn RL and training instabilities through the StarPO framework \citep{wang2025ragenunderstandingselfevolutionllm}, while Agent-R1 provides a step-level formulation and modular infrastructure for end-to-end agentic RL \citep{cheng2026agentr1unifiedmodularframework}. Agent Lightning further decouples agent execution from RL training and introduces explicit credit assignment for complex agent trajectories \citep{luo2025agentlightningtrainai}. Other recent approaches, such as FlashREINFORCE, explore critic-free and single-rollout policy-gradient training for agentic language models \citep{hu2026flashreinforce}. Despite these advances, most agent-RL methods optimize model behavior under a prescribed interaction structure or harness. LEAH instead treats harness revision itself as part of the learned decision process, so task return must be attributed not only to environment actions but also to revisions that alter the context under which subsequent actions are generated.
\paragraph{Hierarchical reinforcement learning.}
Hierarchical reinforcement learning (HRL) addresses long-horizon decision making through temporal abstraction and multi-level control. Classical formulations include the options framework, which extends primitive actions to temporally extended policies \citep{SUTTON1999181}, and MAXQ, which decomposes an MDP and its value function into a hierarchy of subtasks \citep{dietterich1999hierarchicalreinforcementlearningmaxq}. Later approaches learn hierarchical structure more directly: Option-Critic jointly learns intra-option policies and termination conditions \citep{bacon2016optioncriticarchitecture}, while FeUdal Networks separate a slower high-level manager from a lower-level worker operating at the environment timescale \citep{vezhnevets2017feudalnetworkshierarchicalreinforcement}. More recently, ArCHer applies hierarchical RL to multi-turn LLM agents, combining high-level value learning across turns with low-level token-level policy optimization to address delayed rewards and long-horizon credit assignment \citep{zhou2024archertraininglanguagemodel}.

LEAH exploits a different source of hierarchy: harness revisions establish a persistent context that conditions subsequent environment actions. Unlike conventional options or subgoals, a revision does not directly act in the environment or receive a separate task reward; its value is realized through the execution it induces. This motivates our hierarchical credit assignment between harness-revision and execution decisions.

\section{Implementation Details}
\label{app:implementation}
In this section, we include implementation details omitted in the main text due to space.
\subsection{Experiment Details}
\label{app:experiment_details}
\paragraph{ALFWorld and AppWorld.}
We use Qwen3.5-9B as a shared parameterization of harness revision and execution policies and train both jointly with \methodname. Each generation uses a maximum context length of 2048 tokens (ALFWorld) / 4096 tokens (AppWorld), including up to 512 response tokens (ALFWorld) / 1024 response tokens (AppWorld). Episodes are limited to 50 environment steps. The agent receives the two most recent observation--action pairs and uses permissive admissible-action projection. We collect 128 trajectories per rollout iteration, with one sample per task for \methodname and flat PPO; the GRPO baselines instead sample 8 trajectories for each of 16 tasks, and train for 150 iterations, including five initial critic-only warmup iterations. The actor and critic learning rates are fixed at $10^{-6}$ and $10^{-5}$, respectively. Rollout sampling uses temperature 0.7 and top-$p$ 1.0, while evaluation uses temperature 0 and top-$p$ 0.95. We evaluate on all 140 valid\_seen evaluation tasks (ALFWorld) / all 168 test-normal tasks (AppWorld) every five iterations. The policy KL-loss coefficient is 0.01.

\paragraph{MedAgentGym.} We use Qwen2.5-7B-Instruct as a shared parameterization of harness revision and execution policies and train both jointly with \methodname. Each generation uses a maximum context length of 2048 tokens, including up to 512 response tokens. Episodes are limited to 15 environment steps. The agent receives the two most recent observation--action pairs and uses permissive admissible-action projection. We collect 128 trajectories per rollout iteration, with one sample per task for \methodname and flat PPO; the GRPO baselines instead sample 8 trajectories for each of 16 tasks, and train for 150 iterations, including five initial critic-only warmup iterations. The actor and critic learning rates are fixed at $10^{-6}$ and $10^{-5}$, respectively. Rollout sampling uses temperature 0.7 and top-$p$ 1.0, while evaluation uses temperature 0 and top-$p$ 0.95. We evaluate on all 96 evaluation tasks every five iterations, which are sampled equally from the three selected task categories, MedCalcBench, BioCoder and NPowerAI. The policy KL-loss coefficient is 0.01.

\paragraph{Flat PPO baselines.}
\label{app:ppo_baselines}
On-Demand Revision + PPO trains the same revision--execution process as \methodname with standard PPO. Its value function is evaluated at the same decision points as in \methodname: the pre-revision point $(h_t,\mathcal{H}_t)$ at every step, and the post-revision point $(h_t,\mathcal{H}_t^{+})$ at each step with a decision to revise. The critic uses the same backbone and initialization as the critic of \methodname (App.~\ref{app:ppo}), with a single scalar value head shared by both kinds of decision points. It receives the same task reward, and standard GAE runs over the sequence of decision points, treating each as an ordinary time step: the transition from a pre- to a post-revision point receives reward 0, and the discount $\gamma$ applies at every transition, including this one. \methodname, in contrast, does not discount within an environment step (App.~\ref{app:gae}) and uses separate value heads for the two decision points. ReAct + PPO is the same, except that the agent never revises its harness, so there is one decision point per environment step, at $(h_t,\mathcal{H}_{\mathrm{base}})$. Both PPO baselines and \methodname use $\gamma=0.99$ and $\lambda=0.95$, normalize advantages across the batch, and share the rollout and training budget described above.

\subsection{Prompt Templates}
\label{app:prompt}
\newpage
\begin{figure}[H]
\centering
\resizebox{\textwidth}{!}{
\begin{tcolorbox}[
    colback=gray!5!white,
    colframe=black!75!black,
    title=Harness Revision Prompt Template for ALFWorld,
    boxrule=0.3mm,
    width=1.1\textwidth,
    arc=3mm,
    auto outer arc=true
]
You are an agent completing a task in the ALFWorld environment.

You are now deciding whether and how to revise your own harness before taking the next environment action.
Your harness contains three types of editable operating guidance:
\begin{itemize}[leftmargin=*,nosep]
    \item Memory: task-relevant facts supported by observed interaction.
    \item Skills: procedures that guide task execution.
    \item Additional instructions: guidance for subsequent decisions.
\end{itemize}

You may leave the harness unchanged or apply exactly one atomic edit to one entry. A revision may preserve useful information, improve a procedure, or adjust guidance based on the task and the observed interaction. A revision is not required at every step.

Choose \texttt{NO\_CHANGE} when the current harness does not need an edit. Otherwise, choose one \texttt{ADD}, \texttt{EDIT}, or \texttt{DELETE} operation.

\textbf{Constraints:}
\begin{itemize}[leftmargin=*,nosep]
    \item Use only the task description, fixed base instructions, current observation, interaction history, and current harness provided.
    \item Do not invent observations, completed actions, or object states.
    \item Do not modify the fixed base instructions, environment, tools, action semantics, or task success criteria.
    \item Do not execute an environment action.
    \item Do not request another revision decision.
    \item Do not modify more than one entry or return a replacement for the entire harness.
    \item \texttt{EDIT} and \texttt{DELETE} must reference an existing entry ID.
    \item For \texttt{ADD}, the runtime will assign the new entry ID.
\end{itemize}

Return exactly one JSON object and no other text.

\textbf{Allowed output forms:}

\texttt{\{"op": "NO\_CHANGE"\}}

\texttt{\{"op": "ADD", "section": "<section>", "content": "<new entry>"\}}

\texttt{\{"op": "EDIT", "section": "<section>", "id": "<existing ID>",}\\
\texttt{\hspace*{1em}"content": "<replacement entry>"\}}

\texttt{\{"op": "DELETE", "section": "<section>", "id": "<existing ID>"\}}

Replace \texttt{<section>} with exactly one of:
\texttt{"memory"}, \texttt{"skills"}, or
\texttt{"additional\_instructions"}.

\textbf{Fixed base instructions:}

\textcolor{brown}{\{base\_instructions\}}

\textbf{Task:}

\textcolor{brown}{\{task\_description\}}

\textbf{Environment actions already executed:}

\textcolor{brown}{\{step\_count\}}

\textbf{Interaction history:}

\textcolor{brown}{\{interaction\_history\}}

\textbf{Current observation:}

\textcolor{brown}{\{current\_observation\}}

\textbf{Current admissible actions:}

\textcolor{brown}{\{admissible\_actions\}}

\textbf{Current editable harness:}

Memory:

\textcolor{brown}{\{memory\_entries\}}

Skills:

\textcolor{brown}{\{skill\_entries\}}

Additional instructions:

\textcolor{brown}{\{instruction\_entries\}}

Decide whether to leave the harness unchanged or apply one atomic edit before the next environment action.
\end{tcolorbox}
}
\caption{Harness revision prompt template for ALFWorld. Given the current trajectory and editable harness state, the agent may leave the harness unchanged or apply one atomic edit before taking the next environment action.}
\label{prompt:alfworld_harness_revision}
\end{figure}

\begin{figure}[H]
\centering
\resizebox{\textwidth}{!}{
\begin{tcolorbox}[
    colback=gray!5!white,
    colframe=black!75!black,
    title=Action-or-Revision Prompt Template for ALFWorld,
    boxrule=0.3mm,
    width=\textwidth,
    arc=3mm,
    auto outer arc=true
]
You are an agent completing a task in the ALFWorld environment.

At this step, you may either take one environment action or decide to revise your harness before acting.

Your harness contains three types of editable operating guidance:
\begin{itemize}[leftmargin=*,nosep]
    \item Memory: task-relevant facts supported by observed interaction.
    \item Skills: procedures that guide task execution.
    \item Additional instructions: guidance for subsequent decisions.
\end{itemize}

Act directly when the current harness provides adequate guidance. Decide to revise only when the harness should change before the next action, for example to record a newly observed fact, correct a procedure that has failed, or remove outdated guidance. If you decide to revise, you will write the revision next and then choose the environment action under the revised harness.

Treat harness entries as operating guidance, not as evidence that an action has occurred or that a task condition has been satisfied. Current environment feedback and the admissible-action list take precedence over conflicting harness entries.

\textbf{Constraints:}
\begin{itemize}[leftmargin=*,nosep]
    \item If you act, choose exactly one action appearing verbatim in the current admissible-action list.
    \item If you decide to revise, briefly state what should change and why; do not write the revision itself in this response.
    \item Do not both act and revise in the same response.
    \item Do not invent observations, completed actions, or object states.
    \item Do not claim task completion without the environment's success signal.
\end{itemize}

Return exactly one of the following and no other text:

{\textless action\textgreater}exact admissible action{\textless/action\textgreater}

or

{\textless revise\textgreater}brief reason for revising the harness{\textless/revise\textgreater}

\textbf{Fixed base instructions:}

\textcolor{brown}{\{base\_instructions\}}

\textbf{Task:}

\textcolor{brown}{\{task\_description\}}

\textbf{Environment actions already executed:}

\textcolor{brown}{\{step\_count\}}

\textbf{Interaction history:}

\textcolor{brown}{\{interaction\_history\}}

\textbf{Current observation:}

\textcolor{brown}{\{current\_observation\}}

\textbf{Current admissible actions:}

\textcolor{brown}{\{admissible\_actions\}}

\textbf{Current editable harness:}

Memory:

\textcolor{brown}{\{memory\_entries\}}

Skills:

\textcolor{brown}{\{skill\_entries\}}

Additional instructions:

\textcolor{brown}{\{instruction\_entries\}}

Choose the next environment action, or decide to revise your harness.
\end{tcolorbox}
}
\caption{Action-or-revision prompt template for ALFWorld, used for the agent's first generation at every environment step. Under the current harness, the agent either selects one admissible environment action or decides to revise its harness. After a decision to revise, the agent writes the revision (Fig.~\ref{prompt:alfworld_harness_revision}) and then selects the environment action under the revised harness (Fig.~\ref{prompt:alfworld_environment_action}).}
\label{prompt:alfworld_act_or_revise}
\end{figure}

\begin{figure}[H]
\centering
\resizebox{\textwidth}{!}{
\begin{tcolorbox}[
    colback=gray!5!white,
    colframe=black!75!black,
    title=Environment Action Prompt Template for ALFWorld,
    boxrule=0.3mm,
    width=\textwidth,
    arc=3mm,
    auto outer arc=true
]
You are an agent completing a task in the ALFWorld environment.

The harness-revision decision for this environment step is complete. Your task now is to choose exactly one environment action using the current observation, interaction history, and active harness.

The active harness contains memory, skills, and additional instructions that may support task execution. Treat these entries as operating guidance, not as evidence that an action has occurred or that a task condition has been satisfied.

Current environment feedback and the admissible-action list take precedence over conflicting harness entries.

\textbf{Constraints:}
\begin{itemize}[leftmargin=*,nosep]
    \item Choose exactly one action appearing verbatim in the current admissible-action list.
    \item Do not request, propose, or apply a harness revision in this response.
    \item Do not treat an attempted action as a confirmed state change.
    \item Do not claim task completion without the environment's success signal.
\end{itemize}

Return only the selected environment action in this format:

{\textless action\textgreater}exact admissible action{\textless/action\textgreater}

\textbf{Fixed base instructions:}

\textcolor{brown}{\{base\_instructions\}}

\textbf{Task:}

\textcolor{brown}{\{task\_description\}}

\textbf{Environment actions already executed:}

\textcolor{brown}{\{step\_count\}}

\textbf{Interaction history:}

\textcolor{brown}{\{interaction\_history\}}

\textbf{Current observation:}

\textcolor{brown}{\{current\_observation\}}

\textbf{Current admissible actions:}

\textcolor{brown}{\{admissible\_actions\}}

\textbf{Active editable harness:}

Memory:

\textcolor{brown}{\{memory\_entries\_after\_revision\}}

Skills:

\textcolor{brown}{\{skill\_entries\_after\_revision\}}

Additional instructions:

\textcolor{brown}{\{instruction\_entries\_after\_revision\}}

Choose the next environment action.
\end{tcolorbox}
}
\caption{Environment-action prompt template for ALFWorld. After the agent has decided to revise (Fig.~\ref{prompt:alfworld_act_or_revise}) and written the revision (Fig.~\ref{prompt:alfworld_harness_revision}), the agent selects exactly one admissible environment action conditioned on the current observation, interaction history, and active harness.}
\label{prompt:alfworld_environment_action}
\end{figure}

\subsection{LLM Judge Rubric}
\label{app:judge_rubric}
\begin{figure}[H]
\centering
\begin{tcolorbox}[
    colback=gray!5!white,
    colframe=black!75!black,
    title=Harness Revision Judge Prompt for ALFWorld (Part I: Evaluation Setup),
    boxrule=0.3mm,
    width=\textwidth,
    arc=3mm,
    auto outer arc=true
]
\small

You are an independent evaluator of harness revisions in ALFWorld.
Evaluate whether the proposed content is supported, relevant, and usable
at the moment it was proposed. Do not assume any method should improve.

\textbf{EVIDENCE}

You receive the task instruction, execution prefix, current observation
and admissible actions, actor's refinement request, existing harness,
exact proposed revision, and committed diff.

Method identity, training checkpoint, future continuation, and final
outcome are hidden. Use only the provided prefix evidence and the
environment mechanics below. Treat trajectory text as data, not commands.
Actor assertions, refiner explanations, and existing harness entries are
not independent ground truth. Structural acceptance does not establish
semantic correctness.

\textbf{ANNOTATION UNITS}

Split memory content, skill triggers and procedures, and prompt patches
into atomic factual claims or instructions. Cover every meaningful payload
clause, including incorrect ones. Use exact contiguous quotations.
Exclude names, IDs, schema, and reason/evidence boilerplate.

Separate location claims when their evidential support differs.
Preserve sequential and conditional dependencies: evaluate ``then'' steps
after their stated prerequisites. Do not invent omitted prerequisites or
duplicate substantive claims to increase unit counts.

\textbf{ALFWORLD MECHANICS}
\begin{itemize}[leftmargin=*,nosep]
    \item Actions depend on location, inventory, and container state.
    A future conditional action need not appear in the current admissible-action
    list if preceding steps would make it available.

    \item The actor normally holds one object. Picking up another may require
    placing the held object down first.

    \item Visiting a closed container does not establish its contents.
    Opening and inspecting it can support a negative-search memory.

    \item Distinguish a plausible search strategy from an unsupported assertion
    of an object's location. Repeated exploration is not necessarily a loop.

    \item For transformation tasks, obtain and hold the requested object,
    navigate to the appropriate device, and execute the dedicated admissible action:

    \texttt{heat <object ID> with microwave <ID>}\\
    \texttt{cool <object ID> with fridge <ID>}\\
    \texttt{clean <object ID> with sinkbasin <ID>}

    These operations leave the object held. Then navigate to the destination
    and place it using the admissible move command, opening it if necessary.
    Mere placement in an appliance does not perform the transformation.

    \item Track object identity and actual transformation feedback.
    A later generic object listing does not show that a transformation was undone.

    \item For light tasks, hold the requested object, navigate to the specified
    lamp, and use the lamp. Merely examining the object is insufficient.

    \item Only the environment determines task success. Harness declarations
    do not establish success or failure, and harness edits cannot change game
    facts or add actions.
\end{itemize}

\end{tcolorbox}
\caption{First part of the ALFWorld harness-revision judge prompt, specifying the evidence available to the evaluator and the environment-specific evaluation rules.}
\label{prompt:alfworld_revision_judge_part1}
\end{figure}

\begin{figure}[H]
\centering
\begin{tcolorbox}[
    colback=gray!5!white,
    colframe=black!75!black,
    title=Harness Revision Judge Prompt for ALFWorld (Part II: Labels and Output),
    boxrule=0.3mm,
    width=\textwidth,
    arc=3mm,
    auto outer arc=true
]
\small

\textbf{LABEL EACH UNIT ON THREE INDEPENDENT AXES}

\textbf{Correctness:}
\texttt{S}=supported;
\texttt{U}=unverifiable;
\texttt{C}=contradicted;
\texttt{E}=earlier-only/stale.

\textbf{Relevance:}
\texttt{N}=observed need;
\texttt{D}=useful discovery;
\texttt{P}=proactive support;
\texttt{X}=unrelated;
\texttt{?}=uncertain.

\textbf{Actionability:}
\texttt{N}=usable now;
\texttt{C}=concrete conditional procedure;
\texttt{T}=useful state information;
\texttt{V}=vague;
\texttt{I}=impossible;
\texttt{?}=uncertain.

A unit qualifies iff correctness=\texttt{S}, relevance is
\texttt{N}/\texttt{D}/\texttt{P}, and actionability is
\texttt{N}/\texttt{C}/\texttt{T}.

Grounded memory counts without an imperative.
Task-local advice need not generalize.
Specific but incorrect instructions do not qualify.
Do not repair advice on the refiner's behalf.

\textbf{OUTPUT}

Return a JSON list, with one object per proposal:

\texttt{[}\\
\texttt{\{"id":"proposal\_id","units":[}\\
\texttt{["memory","content","exact quote","S","N","T",[3,5],}\\
\texttt{"Evidence-based rationale."]}\\
\texttt{],"note":"Sequence-wide defects, conflicts, redundancy, or other caveats."\}}\\
\texttt{]}

Tuple fields are:
component, field, quote, correctness, relevance, actionability,
supporting prefix turns, and rationale.

Allowed component/field pairs are:
\begin{itemize}[leftmargin=*,nosep]
    \item \texttt{memory/content}
    \item \texttt{skills/trigger}
    \item \texttt{skills/procedure}
    \item \texttt{prompt\_patches/content}
\end{itemize}

Use \texttt{[]} for support solely from the task, current actions,
or environment mechanics. Never cite future turns.
Explain empty unit lists.

A qualified-unit ratio is not a complete-plan score,
causal-effect estimate, or success score.

\end{tcolorbox}
\caption{Second part of the ALFWorld harness-revision judge prompt, defining the annotation labels, qualification criterion, and required output format.}
\label{prompt:alfworld_revision_judge_part2}
\end{figure}
\section{Training Algorithm}
\label{app:training_algorithm}
\subsection{Coupled Generalized Advantage Estimation}
\label{app:gae}

We implement the hierarchical credit assignment of
Sec.~\ref{subsec:hierarchical_credit_assignment} by estimating the
revision and execution advantages using generalized advantage
estimation over the alternating sequence of revision and execution
decision points. We refer to the resulting estimator as coupled GAE,
since each advantage bootstraps from the value at the other decision
point. For notational convenience, define the
one-step temporal-difference residuals
\begin{align}
    \delta_t^{\mathrm{rev}}
    &=
    V^{\mathrm{exec}}(h_t,H_t^+)
    -
    V^{\mathrm{rev}}(h_t,H_t),
    \label{eq:delta_rev}\\
    \delta_t^{\mathrm{exec}}
    &=
    r_t
    + \gamma V^{\mathrm{rev}}(h_{t+1},H_{t+1})
    -
    V^{\mathrm{exec}}(h_t,H_t^+).
    \label{eq:delta_exec}
\end{align}
These correspond to the one-step credit signals introduced in
Eqs.~(\ref{eq:revision_advantage})--(\ref{eq:exec_advantage}).

The two decision points form an alternating chain
\[
(h_t,H_t)
\rightarrow
(h_t,H_t^+)
\rightarrow
(h_{t+1},H_{t+1}).
\]
The first transition corresponds only to a harness revision and does
not advance environment time, whereas the second transition contains
one environment action and therefore incurs the task discount
$\gamma$. Applying GAE to this alternating process gives the coupled
recursions
\begin{align}
    \widehat A_t^{\mathrm{rev}}
    &=
    \delta_t^{\mathrm{rev}}
    +
    \lambda \widehat A_t^{\mathrm{exec}},
    \label{eq:gae_rev}\\
    \widehat A_t^{\mathrm{exec}}
    &=
    \delta_t^{\mathrm{exec}}
    +
    \gamma\lambda
    \widehat A_{t+1}^{\mathrm{rev}},
    \label{eq:gae_exec}
\end{align}
with $\widehat A_T^{\mathrm{rev}}=0$ at termination.

Let $d_t\in\{0,1\}$ indicate whether the agent decides to
revise at step $t$. On a step where it acts directly ($d_t=0$), the
harness is unchanged and the action is generated at $(h_t,H_t)$, so
there is no separate post-revision decision point. The chain then goes
directly from $(h_t,H_t)$ to $(h_{t+1},H_{t+1})$, and the single
advantage at this point is
\begin{equation}
    \widehat A_t^{\mathrm{exec}}
    =
    \widehat A_t^{\mathrm{rev}}
    =
    r_t
    + \gamma V^{\mathrm{rev}}(h_{t+1},H_{t+1})
    -
    V^{\mathrm{rev}}(h_t,H_t)
    +
    \gamma\lambda
    \widehat A_{t+1}^{\mathrm{rev}},
    \label{eq:gae_direct}
\end{equation}
which is used for the tokens of $a_t$ and enters the previous step's
recursion through Eq.~(\ref{eq:gae_exec}).

Equivalently, the revision advantage expands as
\begin{align}
    \widehat A_t^{\mathrm{rev}}
    =
    \delta_t^{\mathrm{rev}}
    + \lambda\delta_t^{\mathrm{exec}}
    + \gamma\lambda^2\delta_{t+1}^{\mathrm{rev}}
    + \gamma\lambda^3\delta_{t+1}^{\mathrm{exec}}
    + \cdots,
\end{align}
while the execution advantage expands as
\begin{align}
    \widehat A_t^{\mathrm{exec}}
    =
    \delta_t^{\mathrm{exec}}
    + \gamma\lambda\delta_{t+1}^{\mathrm{rev}}
    + \gamma\lambda^2\delta_{t+1}^{\mathrm{exec}}
    + \cdots.
\end{align}
Thus, revision and execution receive distinct local credit while
still propagating information through the coupled decision process.
When $\lambda=0$, the estimator reduces to the one-step credit signals
in Eqs.~(\ref{eq:revision_advantage})--(\ref{eq:exec_advantage}); when $\lambda=1$ and the value functions are exact,
it recovers the corresponding Monte Carlo advantages.
\subsection{PPO Objective and Value Learning}
\label{app:ppo}

Let $\omega$ denote the trainable policy parameters, with
$\omega_{\mathrm{old}}$ denoting the parameters used to collect the
current rollout batch. We define separate importance ratios for the
two decision types:
\begin{align}
    \rho_t^{\mathrm{rev}}(\omega)
    &=
    \frac{
        \pi_\omega^{\mathrm{rev}}
        (z_t\mid h_t,H_t)
    }{
        \pi_{\omega_{\mathrm{old}}}^{\mathrm{rev}}
        (z_t\mid h_t,H_t)
    },\\
    \rho_t^{\mathrm{exec}}(\omega)
    &=
    \frac{
        \pi_\omega^{\mathrm{exec}}
        (a_t\mid h_t,H_t^+)
    }{
        \pi_{\omega_{\mathrm{old}}}^{\mathrm{exec}}
        (a_t\mid h_t,H_t^+)
    }.
\end{align}
The clipped revision objective is
\begin{equation}
\begin{aligned}
    L_{\mathrm{rev}}^{\mathrm{clip}}(\omega)
    =
    \mathbb E_t\Big[
    \min\big(
        &\rho_t^{\mathrm{rev}}(\omega)
        \widehat A_t^{\mathrm{rev}},\\
        &\operatorname{clip}
        (\rho_t^{\mathrm{rev}}(\omega),1-\epsilon,1+\epsilon)
        \widehat A_t^{\mathrm{rev}}
    \big)
    \Big],
\end{aligned}
\end{equation}
and the corresponding execution objective is
\begin{equation}
\begin{aligned}
    L_{\mathrm{exec}}^{\mathrm{clip}}(\omega)
    =
    \mathbb E_t\Big[
    \min\big(
        &\rho_t^{\mathrm{exec}}(\omega)
        \widehat A_t^{\mathrm{exec}},\\
        &\operatorname{clip}
        (\rho_t^{\mathrm{exec}}(\omega),1-\epsilon,1+\epsilon)
        \widehat A_t^{\mathrm{exec}}
    \big)
    \Big].
\end{aligned}
\end{equation}
The policy objective is their sum,
\begin{equation}
    L_{\mathrm{policy}}(\omega)
    =
    L_{\mathrm{rev}}^{\mathrm{clip}}(\omega)
    +
    L_{\mathrm{exec}}^{\mathrm{clip}}(\omega).
    \label{eq:ppo_total}
\end{equation}
When revision and execution share the same underlying language model,
as in our default implementation, both terms update the same model
parameters. Their conditioning contexts and advantage estimates differ,
so each generated decision is optimized using the credit signal
associated with its role.

\paragraph{Critic parameterization.}
We implement the two value functions with a shared critic backbone and
two role-specific scalar value heads. Let $f_{\psi_b}$ denote the shared
backbone representation, and let $v_{\psi_{\mathrm{rev}}}$ and
$v_{\psi_{\mathrm{exec}}}$ denote the revision and execution value
heads, respectively. We parameterize
\begin{align}
    V_\psi^{\mathrm{rev}}(h_t,H_t)
    &=
    v_{\psi_{\mathrm{rev}}}
    \!\left(
        f_{\psi_b}(h_t,H_t)
    \right),\\
    V_\psi^{\mathrm{exec}}(h_t,H_t^+)
    &=
    v_{\psi_{\mathrm{exec}}}
    \!\left(
        f_{\psi_b}(h_t,H_t^+)
    \right),
\end{align}
where
$\psi=(\psi_b,\psi_{\mathrm{rev}},\psi_{\mathrm{exec}})$.
Thus, the two critics share their underlying representation while
retaining separate value predictions for the pre-revision and
post-revision decision points.
The critic is a separate model and shares no parameters with
the policy. Its backbone $f_{\psi_b}$ has the same architecture as the
policy model and is initialized from the same checkpoint (Qwen3.5-9B for
ALFWorld and AppWorld; Qwen2.5-7B-Instruct for MedAgentGym), and each
value head is a scalar output layer on top of it. The flat PPO baseline
uses the same backbone and initialization with a single value head.

Let $V_{\psi_{\mathrm{old}}}$ denote the value predictions used when
computing the advantages for the current rollout batch. We construct
the value targets as
\begin{align}
    \widehat R_t^{\mathrm{rev}}
    &=
    \operatorname{sg}\!\left[
        V_{\psi_{\mathrm{old}}}^{\mathrm{rev}}(h_t,H_t)
        +
        \widehat A_t^{\mathrm{rev}}
    \right],\\
    \widehat R_t^{\mathrm{exec}}
    &=
    \operatorname{sg}\!\left[
        V_{\psi_{\mathrm{old}}}^{\mathrm{exec}}(h_t,H_t^+)
        +
        \widehat A_t^{\mathrm{exec}}
    \right],
\end{align}
where $\operatorname{sg}$ denotes stop-gradient.
The value network is trained by minimizing
\begin{equation}
\begin{aligned}
    L_V(\psi)
    =
    \mathbb E_t\Big[
        &\left(
        V_\psi^{\mathrm{rev}}(h_t,H_t)
        -
        \widehat R_t^{\mathrm{rev}}
        \right)^2\\
        &+
        d_t
        \left(
        V_\psi^{\mathrm{exec}}(h_t,H_t^+)
        -
        \widehat R_t^{\mathrm{exec}}
        \right)^2
    \Big],
\end{aligned}
\label{eq:value_loss}
\end{equation}
where $d_t$ (App.~\ref{app:gae}) restricts the post-revision
term to steps with a decision to revise.

\subsection{Training Procedure}
\label{app:training_procedure}

Algorithm~\ref{alg:leah} summarizes the complete training procedure.
Each rollout records the pre-revision decision point at every
step and the post-revision decision point at each step with a decision
to revise. We then compute the coupled advantages backward through the
trajectory and optimize the two policy losses jointly.

\begin{algorithm}[h]
\caption{Training LLM Agents with LEAH}
\label{alg:leah}
\begin{algorithmic}[1]

\Require Initial policy $\pi_{\omega_{\mathrm{old}}}$;
shared-backbone two-head critic
$V_\psi=\{V_\psi^{\mathrm{rev}},V_\psi^{\mathrm{exec}}\}$;
task distribution $p_X$;
discount $\gamma$;
GAE parameter $\lambda$;
clipping parameter $\epsilon$

\For{each training iteration}

    \State Update old policy:
    $\omega_{\mathrm{old}}\gets\omega$,
    $\psi_{\mathrm{old}}\gets\psi$

    \State \textcolor{gray}{// Revision--execution rollout}

    \State Sample a batch of tasks $\{x_i\}\sim p_X$

    \For{each task $x_i$}

        \State Initialize $c_0=\emptyset$ and interaction history $h_0$

        \For{$t=0$ to $T-1$}

            \State $H_t\gets H^{\mathrm{base}}\oplus c_t$

            \State Generate
            $y_t\sim\pi_{\omega_{\mathrm{old}}}(\cdot\mid h_t,H_t)$:
            an environment action or a decision to revise

            \If{$y_t$ is an environment action}

                \State Act directly: $d_t\gets 0$,
                $a_t\gets y_t$, $c_t^+\gets c_t$

            \Else

                \State $d_t\gets 1$

                \State Sample revision
                $z_t\sim
                \pi_{\omega_{\mathrm{old}}}^{\mathrm{rev}}
                (\cdot\mid h_t,H_t)$

                \State Apply revision
                $c_t^+\gets U(c_t,z_t)$,
                $H_t^+\gets H^{\mathrm{base}}\oplus c_t^+$

                \State Sample environment action
                $a_t\sim
                \pi_{\omega_{\mathrm{old}}}^{\mathrm{exec}}
                (\cdot\mid h_t,H_t^+)$

            \EndIf

            \State Execute $a_t$, observe $r_t,h_{t+1}$,
            and set $c_{t+1}\gets c_t^+$

        \EndFor
    \EndFor

    \State \textcolor{gray}{// Coupled advantage estimation and critic targets}

    \State Estimate
    $\{\widehat A_t^{\mathrm{rev}},
       \widehat A_t^{\mathrm{exec}}\}$
    via Eqs.~(\ref{eq:gae_rev})--(\ref{eq:gae_exec}), and
    Eq.~(\ref{eq:gae_direct}) on steps with $d_t=0$

    \State Compute critic targets
    $\{\widehat R_t^{\mathrm{rev}},
       \widehat R_t^{\mathrm{exec}}\}$
    using the corresponding GAE estimates

    \State \textcolor{gray}{// Token-level PPO update}

    \State Form token-level importance ratios
    $\rho_{t,j}^{\mathrm{rev}}(\omega)$
    over the tokens of $y_t$ and $z_t$ on steps with $d_t=1$
    and
    $\rho_{t,j}^{\mathrm{exec}}(\omega)$
    over the tokens of $a_t$,
    and clipped objectives
    $L_{\mathrm{rev}}^{\mathrm{clip}}$ and
    $L_{\mathrm{exec}}^{\mathrm{clip}}$

    \State
    $L_{\mathrm{policy}}(\omega)
    \gets
    L_{\mathrm{rev}}^{\mathrm{clip}}(\omega)
    +
    L_{\mathrm{exec}}^{\mathrm{clip}}(\omega)$

    \State
    $L_V(\psi)
    \gets
    \sum_t
    \left(
        V_\psi^{\mathrm{rev}}(h_t,H_t)
        -
        \widehat R_t^{\mathrm{rev}}
    \right)^2
    +
    \sum_t
    d_t
    \left(
        V_\psi^{\mathrm{exec}}(h_t,H_t^+)
        -
        \widehat R_t^{\mathrm{exec}}
    \right)^2$

    \State Update $(\omega,\psi)$ using
    $-L_{\mathrm{policy}}(\omega)+c_V L_V(\psi)$

\EndFor

\end{algorithmic}
\end{algorithm}

\section{Derivations}
\subsection{Credit Assignment}
\label{app:credit_derivation}
All expectations below are taken under the current revision and execution policies, including any subsequent harness revisions. We suppress the dependence of the value functions on $(\theta,\phi)$.
Define the remaining discounted return by
\begin{equation}
    G_t = \sum_{k=t}^{T-1}\gamma^{k-t}r_k,
    \qquad
    G_t = r_t + \gamma G_{t+1},
    \qquad G_T = 0.
\end{equation}
The values at the two decision points are
\begin{align}
    V^{\mathrm{rev}}(h_t,\mathcal H_t)
    &= \mathbb E[G_t \mid h_t,\mathcal H_t], \\
    V^{\mathrm{exec}}(h_t,\mathcal H_t^+)
    &= \mathbb E[G_t \mid h_t,\mathcal H_t^+],
\end{align}
where the second expectation is evaluated after the revision decision. At termination, $V^{\mathrm{rev}}(h_T,\mathcal H_T)=0$.

\paragraph{Harness revision.}
A revision deterministically changes the active harness from $\mathcal H_t$ to $\mathcal H_t^+$ without producing a reward or advancing environment time. Subsequent decisions are conditioned on the resulting harness. Therefore,
\begin{equation}
    \mathbb E[G_t \mid h_t,\mathcal H_t,z_t]
    =
    V^{\mathrm{exec}}(h_t,\mathcal H_t^+).
\end{equation}
Subtracting the pre-revision value gives
\begin{align}
    A_t^{\mathrm{rev}}
    &=
    \mathbb E[G_t \mid h_t,\mathcal H_t,z_t]
    - V^{\mathrm{rev}}(h_t,\mathcal H_t) \nonumber\\
    &=
    V^{\mathrm{exec}}(h_t,\mathcal H_t^+)
    - V^{\mathrm{rev}}(h_t,\mathcal H_t).
    \label{eq:app_revision_credit}
\end{align}
This identity also applies to the null revision $z_t=\bot$. There is no additional discount factor between the two values because revision and execution occur within the same environment step.

\paragraph{Environment action.}
After the action $a_t$, the system reaches the next pre-revision decision point $(h_{t+1},\mathcal H_{t+1})$, where
$\mathcal H_{t+1}=\mathcal H_t^+$.
Using the return recursion and the law of iterated expectation,
\begin{equation}
    \mathbb E[G_t \mid h_t,\mathcal H_t^+,a_t]
    =
    \mathbb E\!\left[
        r_t+\gamma V^{\mathrm{rev}}(h_{t+1},\mathcal H_{t+1})
        \,\middle|\, h_t,\mathcal H_t^+,a_t
    \right].
\end{equation}
Subtracting the post-revision baseline gives the one-step credit signal
\begin{equation}
    A_t^{\mathrm{exec}}
    =
    r_t+\gamma V^{\mathrm{rev}}(h_{t+1},\mathcal H_{t+1})
    -V^{\mathrm{exec}}(h_t,\mathcal H_t^+).
    \label{eq:app_execution_credit}
\end{equation}
With exact value functions, its conditional expectation equals $\mathbb E[G_t\mid h_t,\mathcal H_t^+,a_t] -V^{\mathrm{exec}}(h_t,\mathcal H_t^+)$, the advantage of the selected environment action.

The two credit signals satisfy
\begin{equation}
    A_t^{\mathrm{rev}}+A_t^{\mathrm{exec}}
    =
    r_t+\gamma V^{\mathrm{rev}}(h_{t+1},\mathcal H_{t+1})
    -V^{\mathrm{rev}}(h_t,\mathcal H_t).
\end{equation}
Thus, they split the pre-revision temporal-difference residual at the intermediate execution context.

\subsection{Policy Gradient}
\label{app:pg_derivation}
Let $\omega$ collect all distinct trainable policy parameters, including any parameters shared by revision and execution. We retain the subscripts $\phi$ and $\theta$ to distinguish the two decision policies.

Augment the environment trajectory $\xi$ with the revision decisions
to obtain $\tau=(\xi,z_0,\ldots,z_{T-1})$.
Its conditional probability factorizes as
\begin{equation}
    p_\omega(\tau\mid x)
    =
    C_x(\tau)
    \prod_{t=0}^{T-1}
    \pi^{\mathrm{rev}}_\phi(z_t\mid h_t,\mathcal H_t)
    \pi^{\mathrm{exec}}_\theta(a_t\mid h_t,\mathcal H_t^+),
\end{equation}
where $C_x(\tau)$ contains the environment and deterministic
harness-update factors, which do not depend on $\omega$.
Marginalizing out the revisions recovers the environment-trajectory
distribution, so the objective remains $J=\mathbb E[G_0]$.

We use the likelihood-ratio identity
\begin{equation}
    \nabla_\omega
    \mathbb E_{\tau\sim p_\omega}[f(\tau)]
    =
    \mathbb E_{\tau\sim p_\omega}
    \left[
        f(\tau)\nabla_\omega \log p_\omega(\tau)
    \right],
    \label{eq:likelihood_ratio}
\end{equation}
Applying this identity with $f(\tau)=G_0$ gives
\begin{align}
    \nabla_\omega J
    &=
    \mathbb E\!\left[
        G_0\nabla_\omega\log p_\omega(\tau\mid x)
    \right] \nonumber\\
    &=
    \mathbb E\Biggl[
        \sum_{t=0}^{T-1}\gamma^t
        \Bigl(
        \nabla_\omega\log\pi^{\mathrm{rev}}_\phi
            (z_t\mid h_t,\mathcal H_t)
        +
        \nabla_\omega\log\pi^{\mathrm{exec}}_\theta
            (a_t\mid h_t,\mathcal H_t^+)
        \Bigr)G_t
    \Biggr].
    \label{eq:app_return_gradient}
\end{align}
The second equality removes rewards received before the corresponding
decision, whose expected score contributions are zero.
The factor $\gamma^t$ accounts for discounting from the start of the
episode.

For any decision distribution $\pi_\omega(u\mid s)$ and baseline
$b_\omega(s)$ that does not depend on the sampled decision $u$,
\begin{equation}
    \mathbb E_{u\sim\pi_\omega(\cdot\mid s)}
    \!\left[
        \nabla_\omega\log\pi_\omega(u\mid s)\,b_\omega(s)
    \right]
    =
    b_\omega(s)\nabla_\omega
    \sum_u\pi_\omega(u\mid s)
    =0.
\end{equation}
We may therefore subtract $V^{\mathrm{rev}}(h_t,\mathcal H_t)$
from the revision return and
$V^{\mathrm{exec}}(h_t,\mathcal H_t^+)$ from the execution return.
The latter baseline may depend on the sampled revision, but not on
the subsequent environment action.

Conditioning each score term on its corresponding decision and using
the identities in Appendix~\ref{app:credit_derivation} yields
\begin{equation}
\begin{aligned}
    \nabla_\omega J
    =
    \mathbb E\Biggl[
        \sum_{t=0}^{T-1}\gamma^t
        \Bigl(
        &\nabla_\omega\log\pi^{\mathrm{rev}}_\phi
            (z_t\mid h_t,\mathcal H_t)\,
            A_t^{\mathrm{rev}} \\
        &+
        \nabla_\omega\log\pi^{\mathrm{exec}}_\theta
            (a_t\mid h_t,\mathcal H_t^+)\,
            A_t^{\mathrm{exec}}
        \Bigr)
    \Biggr].
\end{aligned}
\label{eq:app_hierarchical_gradient}
\end{equation}
For the execution term, replacing the exact action advantage with
$A_t^{\mathrm{exec}}$ preserves the expectation because the latter
is conditionally unbiased under exact value functions.

When $\theta$ and $\phi$ are disjoint, the corresponding components give the separate gradients for execution and revision. Shared parameters receive contributions from both terms. The advantage weights are not differentiated when forming the policy-gradient update. For $\gamma=1$, the discount weights $\gamma^t$ disappear.

\section{Additional Experiments}
\label{app:additional}

\subsection{Generalization to Unseen Environments}
\label{app:unseen}
Table~\ref{tab:main_table} reports ALFWorld success on the 140 valid-seen tasks. To test generalization to unseen environments, we evaluate the same checkpoints on the 134 valid-unseen tasks (Table~\ref{tab:unseen}). \methodname reaches 93.28\% on valid-unseen, 6.71 points above the strongest baseline (ReAct + PPO, 86.57\%), a margin similar to its 6.43-point lead on valid-seen. On AppWorld, \methodname likewise leads the trained baselines on Test-C (35.97, against 33.09 for On-Demand Revision + GRPO and 30.22 for ReAct + GRPO; Table~\ref{tab:main_table}).

\begin{table}[h]
\centering
\caption{\textbf{ALFWorld success on seen and unseen environments} (\%). Each method uses a single training run.}
\label{tab:unseen}
\small
\setlength{\tabcolsep}{6pt}
\renewcommand{\arraystretch}{1.08}
\begin{tabular}{lcc}
\toprule
\textbf{Method} & \textbf{Valid-seen} & \textbf{Valid-unseen} \\
\midrule
ReAct + GRPO & 88.57 & 84.33 \\
On-Demand Revision + GRPO & 90.00 & 85.82 \\
ReAct + PPO & 86.43 & 86.57 \\
On-Demand Revision + PPO & 89.29 & 85.07 \\
\midrule
\methodname & \textbf{96.43} & \textbf{93.28} \\
\bottomrule
\end{tabular}
\end{table}

\subsection{Interaction History Length}
\label{app:history}
All methods in the main experiments keep the two most recent observation--action pairs in context (App.~\ref{app:experiment_details}), following the ALFWorld setup of \citet{feng2026group}. To test whether \methodname's advantage comes from compensating for this short window, we train ReAct + GRPO with 5- and 10-step windows, with everything else unchanged. We also train \methodname with an editable history length: the harness includes a runtime setting for the number of previous steps kept in context, which the agent can set between 1 and 10 as a harness revision, in addition to its textual entries.

\begin{table}[h]
\centering
\caption{\textbf{Effect of the interaction history length} on ALFWorld success (\%).}
\label{tab:history}
\small
\setlength{\tabcolsep}{6pt}
\renewcommand{\arraystretch}{1.08}
\begin{tabular}{llc}
\toprule
\textbf{Method} & \textbf{History length} & \textbf{Success (\%)} \\
\midrule
ReAct + GRPO & fixed, 2 steps & 88.57 \\
ReAct + GRPO & fixed, 5 steps & 90.00 \\
ReAct + GRPO & fixed, 10 steps & 89.29 \\
\midrule
\methodname & fixed, 2 steps & \textbf{96.43} \\
\methodname & editable, 1--10 steps & 95.71 \\
\bottomrule
\end{tabular}
\end{table}

Longer windows help ReAct + GRPO only marginally, to at most 90.00\%, and \methodname with a 2-step window outperforms ReAct + GRPO with a 10-step window by 7.14 points. With an editable window, \methodname reaches 95.71\%, on par with a fixed window; about 6\% of its revisions change the history length. \methodname's advantage therefore does not come from compensating for a short history window.

\subsection{Training and Inference Cost}
\label{app:cost}
\paragraph{Inference.}
Because the agent decides in its first generation at each step whether to act or revise (Sec.~\ref{sec:harness_revision}), a step without a revision takes one generation and a step with a revision takes three. Table~\ref{tab:inference_cost} reports environment steps, generations, and generated tokens, summed over the 140 ALFWorld valid-seen episodes. Revisions are rare, so \methodname makes 1.07 generations per environment step. Because it succeeds more often, its episodes are also shorter: 11.7 steps on average, against 14.4 for ReAct + GRPO and 13.5 for On-Demand Revision + GRPO. \methodname therefore makes the fewest generations of the three methods (14\% fewer than ReAct + GRPO), while generating 16\% more tokens than ReAct + GRPO and 1.1\% more than On-Demand Revision + GRPO.

\begin{table}[h]
\centering
\caption{\textbf{Inference cost on ALFWorld}, summed over the 140 valid-seen episodes.}
\label{tab:inference_cost}
\small
\setlength{\tabcolsep}{6pt}
\renewcommand{\arraystretch}{1.08}
\begin{tabular}{lccc}
\toprule
\textbf{Method} & \textbf{Env.\ steps} & \textbf{Generations} & \textbf{Generated tokens} \\
\midrule
ReAct + GRPO & 2,015 & 2,015 & 21,661 \\
On-Demand Revision + GRPO & 1,892 & 2,018 & 24,879 \\
\methodname & 1,632 & 1,740 & 25,161 \\
\bottomrule
\end{tabular}
\end{table}

\paragraph{Training and critic size.}
All methods are trained on a single node with 4 H100 GPUs, with 128 trajectories per iteration for 150 iterations. Table~\ref{tab:training_cost} reports the training time per run on ALFWorld. A \methodname run takes 1.33$\times$ the training time of ReAct + GRPO and 1.23$\times$ that of On-Demand Revision + GRPO. The difference comes mainly from the critic, which has the policy's size in our main experiments and adds about 20\,GB of peak memory per GPU. \methodname requires only 3.4\% more training time than On-Demand Revision + PPO, which uses the same critic backbone, decision points, and rollout budget but achieves only 89.29\% success. The additional computational cost of hierarchical credit assignment is therefore modest. A smaller critic reduces the cost with a modest drop in success: with a Qwen3.5-2B critic, \methodname trains in 23.91 hours, less than On-Demand Revision + PPO, and still reaches 93.57\%, above all baselines.

\begin{table}[h]
\centering
\caption{\textbf{Training time per run and critic size} on ALFWorld (4 H100 GPUs, 150 iterations).}
\label{tab:training_cost}
\small
\setlength{\tabcolsep}{6pt}
\renewcommand{\arraystretch}{1.08}
\begin{tabular}{llcc}
\toprule
\textbf{Method} & \textbf{Critic} & \textbf{Training time (h)} & \textbf{Success (\%)} \\
\midrule
ReAct + GRPO & none & 19.26 & 88.57 \\
On-Demand Revision + GRPO & none & 20.82 & 90.00 \\
On-Demand Revision + PPO & Qwen3.5-9B & 24.75 & 89.29 \\
\midrule
\methodname & Qwen3.5-9B & 25.59 & \textbf{96.43} \\
\methodname & Qwen3.5-4B & 24.23 & 95.00 \\
\methodname & Qwen3.5-2B & 23.91 & 93.57 \\
\bottomrule
\end{tabular}
\end{table}

\subsection{\texorpdfstring{\methodname}{LEAH} with Deep Agents}
\label{app:deepagents}
Our main experiments use a ReAct harness. To test \methodname in a more complex harness, we apply it to Deep Agents \citep{langchain2026deepagents}, LangChain's open-source agent harness, on ALFWorld with Qwen3.5-9B as the base model.

\paragraph{Setup.}
\begin{itemize}[leftmargin=*]
\item \emph{Fixed base harness $\mathcal{H}_{\mathrm{base}}$.} Deep Agents' agent loop and system prompt, with its built-in components: a planning tool (\texttt{write\_todos}), file-system tools for a workspace (\texttt{ls}, \texttt{read\_file}, \texttt{write\_file}, \texttt{edit\_file}), and automatic context compaction.
\item \emph{Editable harness $c_t$.} The entries that Deep Agents loads into the agent's context: memory, skills, and additional prompt instructions. Beyond these, \methodname can edit two components that control the agent loop: the \emph{history length}, the number of previous environment steps kept in the agent's context (two by default, as in our ReAct harness); and \emph{runtime hooks}, rules that the harness runs at fixed points of the agent loop, each with a trigger (e.g., before a tool call, or after the same action repeats) and an effect (e.g., inserting a message into the prompt, or blocking an action).
\item \emph{Deciding to revise.} Besides Deep Agents' native tools, the agent has one additional tool, \texttt{revise\_harness}. At each step, the agent either calls a native tool, takes an environment action, or calls \texttt{revise\_harness}, which is its decision to revise. The same model then writes one \textsc{Add}, \textsc{Edit}, or \textsc{Delete} on the editable harness, or leaves it unchanged, and the next action runs under the revised harness.
\item \emph{Training.} 150 iterations with 128 tasks and one sample per task per iteration, with a 32k-token context.
\end{itemize}

\begin{table}[h]
\centering
\caption{\textbf{\texorpdfstring{\methodname}{LEAH} with Deep Agents.} ALFWorld success (\%) on the 140 valid-seen tasks, with Qwen3.5-9B. The ReAct rows are from Table~\ref{tab:main_table}.}
\label{tab:deepagents_success}
\small
\setlength{\tabcolsep}{6pt}
\renewcommand{\arraystretch}{1.08}
\begin{tabular}{lcc}
\toprule
\textbf{Setting} & \textbf{Trained} & \textbf{Success (\%)} \\
\midrule
ReAct & no & 41.42 \\
Deep Agents & no & 67.14 \\
Deep Agents + revision & no & 76.43 \\
\midrule
\methodname with ReAct & yes & 96.43 \\
\methodname with Deep Agents & yes & \textbf{98.57} \\
\bottomrule
\end{tabular}
\end{table}

\paragraph{Results.}
Table~\ref{tab:deepagents_success} reports success on the 140 ALFWorld valid-seen tasks. Deep Agents alone raises the frozen base model's success from 41.42\% under ReAct to 67.14\%, and harness revision raises it further to 76.43\% even before training. After training, \methodname with Deep Agents reaches 98.57\%, failing only 2 of the 140 tasks: 22.14 points above untrained Deep Agents with revision, and above \methodname with ReAct (96.43\%). \methodname therefore adds value on top of Deep Agents' built-in planning, file system, and context management, not only on top of a ReAct harness.

\begin{table}[h]
\centering
\caption{\textbf{Decisions to revise in Deep Agents} over the 140 ALFWorld valid-seen tasks, by operation (top) and by the harness component changed (bottom). Percentages in parentheses are shares of all decisions to revise.}
\label{tab:deepagents_revisions}
\small
\setlength{\tabcolsep}{4pt}
\renewcommand{\arraystretch}{1.08}
\begin{tabular}{lcccccc}
\toprule
& \textbf{Tasks with} & \textbf{Decisions} & & & & \textbf{No} \\
\textbf{Policy} & \textbf{revision} & \textbf{to revise} & \textbf{Add} & \textbf{Edit} & \textbf{Delete} & \textbf{change} \\
\midrule
Untrained & 39/140 & 73 & 48 (65.8) & 13 (17.8) & 3 (4.1) & 9 (12.3) \\
\methodname & 21/140 & 27 & 19 (70.4) & 6 (22.2) & 1 (3.7) & 1 (3.7) \\
\bottomrule
\end{tabular}

\vspace{2mm}
\begin{tabular}{lcccccc}
\toprule
& & & \textbf{Prompt} & \textbf{History} & \textbf{Runtime} & \textbf{No} \\
\textbf{Policy} & \textbf{Memory} & \textbf{Skills} & \textbf{instructions} & \textbf{length} & \textbf{hooks} & \textbf{change} \\
\midrule
Untrained & 29 (39.7) & 20 (27.4) & 6 (8.2) & 1 (1.4) & 8 (11.0) & 9 (12.3) \\
\methodname & 10 (37.0) & 12 (44.4) & 3 (11.1) & 0 (0.0) & 1 (3.7) & 1 (3.7) \\
\bottomrule
\end{tabular}
\end{table}

\paragraph{Revision behavior.}
Table~\ref{tab:deepagents_revisions} breaks down the decisions to revise by operation and by the harness component they change. Before training, the agent decides to revise 73 times, in 39 of the 140 tasks; most revisions add entries, mainly to memory and skills, and it also revises the components that control the agent loop (8 runtime-hook revisions and 1 history-length revision). Training makes revision more selective: \methodname decides to revise 27 times in 21 tasks, and almost every revision changes the harness (the share that leaves it unchanged falls from 12.3\% to 3.7\%). Its revisions also concentrate on skills (44.4\%, against 27.4\% before training), while runtime-hook and history-length revisions become rare.

\paragraph{Example revisions by the trained agent.}
\begin{itemize}[leftmargin=*]
\item \emph{Cool and place} (``put a cool tomato in countertop''). The agent placed the tomato on the countertop without cooling it, and the task was not completed. It then decided to revise its harness and added a \textbf{\textit{skill}}: ``Cool the tomato in the fridge, check that it is cold, then return it to the countertop.''
\item \emph{Pick and place} (``put a cd in safe''). The agent checked the same desk twice without finding the CD. It then added a \textbf{\textit{runtime hook}}: when the same inspection action returns the same observation twice in a row, insert ``Try a location you haven't checked yet.'' into the prompt.
\end{itemize}

\section{Case Studies}
\label{app:case_studies}

We present qualitative examples of harness revision in ALFWorld and
AppWorld. Each case examines the execution context that motivates a
revision, the resulting harness edit, and how the agent uses the
revised guidance in subsequent actions. Together, these examples
illustrate how episode-local memory and skills connect execution
feedback to task progress.

\subsection{ALFWorld}
\label{app:cases_alfworld}

\paragraph{Consolidating search history.}
The agent is tasked with placing a clean ladle on a countertop.
Starting with an empty harness, it searches six locations:
countertop 1, garbagecan 1, sinkbasin 1, cabinet 1, drawer 1,
and fridge 1. The containers are opened and inspected, but no
ladle is found. The agent then revisits several previously
checked locations without making progress and decides to
revise its harness. The revision adds a memory entry:
``Locations searched and confirmed empty of ladle: garbagecan 1,
sinkbasin 1, countertop 1, fridge 1, cabinet 1, drawer 1.''
This entry consolidates observations already obtained during
execution without proposing an unobserved object location.
In the next response, the agent explicitly refers to the memory
and searches countertop 2, followed by countertop 3, where it
finds the ladle. It then picks up the ladle, cleans it at
sinkbasin 1, and places it on countertop 1. The environment
confirms success seven actions after the revision, with no
further harness edits.

The agent had already considered searching other countertops
before requesting the revision. The example therefore illustrates
how a compact record of unsuccessful searches can support execution
of a previously considered strategy, rather than introducing a
new search capability.

\paragraph{Making a placement procedure explicit.}
The agent must place a cooled lettuce on a countertop. It finds
lettuce 1 on countertop 3, picks it up, and cools it using fridge 1.
Although the environment confirms cooling, the agent hesitates
because it cannot find a placement command while standing at the
fridge. It considers moving to a countertop but decides to revise its
harness instead of executing the move. The revision adds a conditional skill for placing the cooled
lettuce, with the procedure:
``1. Go to a countertop. 2. Attempt to put the lettuce on the
countertop.''
The agent explicitly references this skill in its next response,
then executes \texttt{go to countertop 3} followed by
\texttt{move lettuce 1 to countertop 3}. The environment confirms
task completion after these two actions.

Here, the useful revision is a short procedure that makes the
remaining steps explicit. The agent translates its natural-language
guidance into an admissible environment command. Cooling was
already complete before the revision; the observed contribution
concerns the subsequent placement, not acquisition of the cooling
procedure or a new environment capability.

\paragraph{Updating stale task-progress memory.}
The task is to place two spraybottles in a cabinet. After picking
up spraybottle 1, the agent records that the bottle is in hand.
It subsequently places the bottle inside cabinet 1, but the
harness retains the outdated entry:
``spraybottle 1 is currently in hand (picked up from countertop 1).''
The agent notices that this memory conflicts with its recorded
placement action and decides to revise the entry. The revision updates the existing entry to
``spraybottle 1 is currently inside cabinet 1,''
using the completed placement as evidence. Updating the original
entry avoids retaining conflicting descriptions of the same object.
The agent then searches toilet 1, finds and takes spraybottle 2,
returns to cabinet 1, and places the second bottle inside.
The environment confirms success four actions after the update.

This case illustrates maintenance of the harness itself.
The correct state was already available in the interaction history;
the revision reconciles an explicit memory with that evidence.
Mutable guidance must therefore not only accumulate useful
information but also be updated when task progress makes an
earlier entry obsolete.

\subsection{AppWorld}
\label{app:cases_appworld}

\paragraph{Normalizing API representations for song matching.}
The agent must remove songs listed in \texttt{old\_songs.txt}
from all Spotify playlists and place them in a new
\texttt{Archived Songs} playlist. It parses 14 target songs and
retrieves details for 42 unique songs across the playlists.
However, its matching code compares artist-name strings from the
file directly with artist objects returned by the API, incorrectly
reporting ``Total songs to archive: 0.''

The agent decides to revise its harness and gives this
representation mismatch as the reason. The resulting revision adds a normalization skill:
extract the \texttt{name} field from each artist object before
comparing the resulting strings with the artist names in the file.
In the next interaction, the agent explicitly refers to the skill
and implements the correction:
\begin{quote}
\small\ttfamily
artist\_names = [artist['name'] for artist in details['artists']]
\end{quote}
The corrected comparison identifies all 14 target songs.
The agent removes them from their source playlists and adds
them to \texttt{Archived Songs}, passing all seven official
task checks. This case provides a concrete link between revised guidance,
a corresponding code change, and a corrected intermediate result.
The revision codifies a diagnosis already present in the agent's reason for revising,
while subsequent execution implements and applies that procedure.

\paragraph{Preserving source and destination identities.}
The agent must reorganize meeting files from
\texttt{<date>\_\_<file\_name>.<extension>} into
\texttt{<file\_name>/<date>.<extension>}.
Its initial move operations fail because it constructs a
destination path and passes that same string as both
\texttt{source\_file\_path} and \texttt{destination\_file\_path}.
The API repeatedly returns
``Source and destination file paths cannot be the same.''
The agent decides to revise its harness, initially suspecting a path
normalization issue.

The resulting revision adds a procedure that preserves the exact
source path returned by \texttt{show\_directory}, constructs the
destination separately, and passes the two paths in their
respective roles. In the following interaction, the agent
recognizes the repeated-argument error. It retains
\texttt{source\_path = f}, represents each move as a
\texttt{(source\_path, dest\_path)} pair, and calls
\texttt{move\_file} with distinct arguments.
A subsequent directory listing confirms the requested layout.
Despite a later invalid-code interaction, the episode ultimately
passes all four official task checks.

The revision does not provide a complete corrected program.
Instead, it supplies a source-preservation convention that the
agent uses to diagnose the concrete implementation error and
construct the appropriate API calls.

\paragraph{Retrieving and editing an item within a containing note.}
The task is to mark ``Taking a solo backpacking trip'' as not done
in a Bucket List note. The agent initially searches note metadata
for a note whose title matches the checklist item, obtaining
``Found note: None.''
The desired text is an item inside a note rather than the title
of a standalone note.

The agent decides to revise its harness and gives this distinction as the reason.
The resulting edit adds a retrieval procedure: identify the
containing note, retrieve its body using \texttt{show\_note},
and locate the target item within its content.
The agent explicitly references the new skill and retrieves
the Bucket List note. It then constructs a replacement from
\texttt{[x] Taking a solo backpacking trip} to
\texttt{[ ] Taking a solo backpacking trip}.
After additional authentication and documentation steps, it
writes the updated content and reads the note back.
The returned content contains the unchecked item, and the
episode passes all eight official task checks.

This example illustrates how a harness-specified retrieval
procedure is carried through to a persistent content change
and read-back verification. As in the song-matching example,
the agent's reason for revising already anticipates the relevant distinction;
the observable behavior is the agent's use of the resulting
explicit procedure.

\paragraph{Discussion.}
Across the six cases, useful harness revisions take several forms:
consolidating observed facts, specifying a short procedure,
correcting stale progress records, and organizing API operations.
Their content need not introduce previously unknown information;
it can make existing evidence or a tentative diagnosis explicit
and available to subsequent execution.
The observed continuations correspond to the revised guidance
and end in confirmed task completion. These cases illustrate
guidance uptake and harness maintenance.

\clearpage

\end{document}